%% file: main.tex
\documentclass[10pt,twocolumn,letterpaper]{article}

\usepackage[pagenumbers]{cvpr} 

\input{sec/preamble}
\definecolor{cvprblue}{rgb}{0.21,0.49,0.74}
\usepackage[pagebackref,breaklinks,colorlinks,allcolors=cvprblue]{hyperref}

\def\confName{CVPR}
\def\confYear{2027}

\title{Mono4D: Lifting Single-Image 3D Gaussian Reconstruction to Coherent 4D Scenes from Monocular Videos}

\author{
Jingrui Ye$^{1,2,3\ast}$, Ziqi Zhang$^{1,2}$, Linjie Guan$^{2}$, Zhongang Qi$^{2\dagger}$, Lixin Gao$^{2}$, Kanzhi Wu$^{2}$, \\ Wei Li$^2$, Yuhuan Xie$^4$, Yuzhi Huang$^1$, Chao Wang$^3$, Ronggang Wang$^3$, Yujiu Yang$^{1\dagger}$ \\
$^1$Tsinghua University, Shenzhen International Graduate School, \\ $^2$BlueImage, vivo,
$^3$Peng Cheng Laboratory, $^4$University of Hong Kong
}

\usepackage{tabularx}
\usepackage{makecell}
\usepackage{hyperref}
\usepackage{url}
\usepackage{enumitem}
\usepackage{booktabs}
\usepackage{multirow}
\usepackage{graphicx}
\usepackage{caption}
\usepackage{diagbox}
\usepackage{tikz}
\usepackage{wrapfig}
\usepackage{cuted}
\usepackage{caption}
\usepackage{amsmath}

\usepackage{xcolor}
\usepackage{xcolor,colortbl}
\definecolor{tab_first}{RGB}{204,232,207}   
\definecolor{tab_second}{RGB}{255,242,204}  

\newcommand{\inlinesection}[1]{\textbf{#1}}
\DeclareMathOperator*{\argmin}{arg\,min}

\begin{document}
\maketitle

\begin{strip}
\centering
\includegraphics[width=\textwidth]{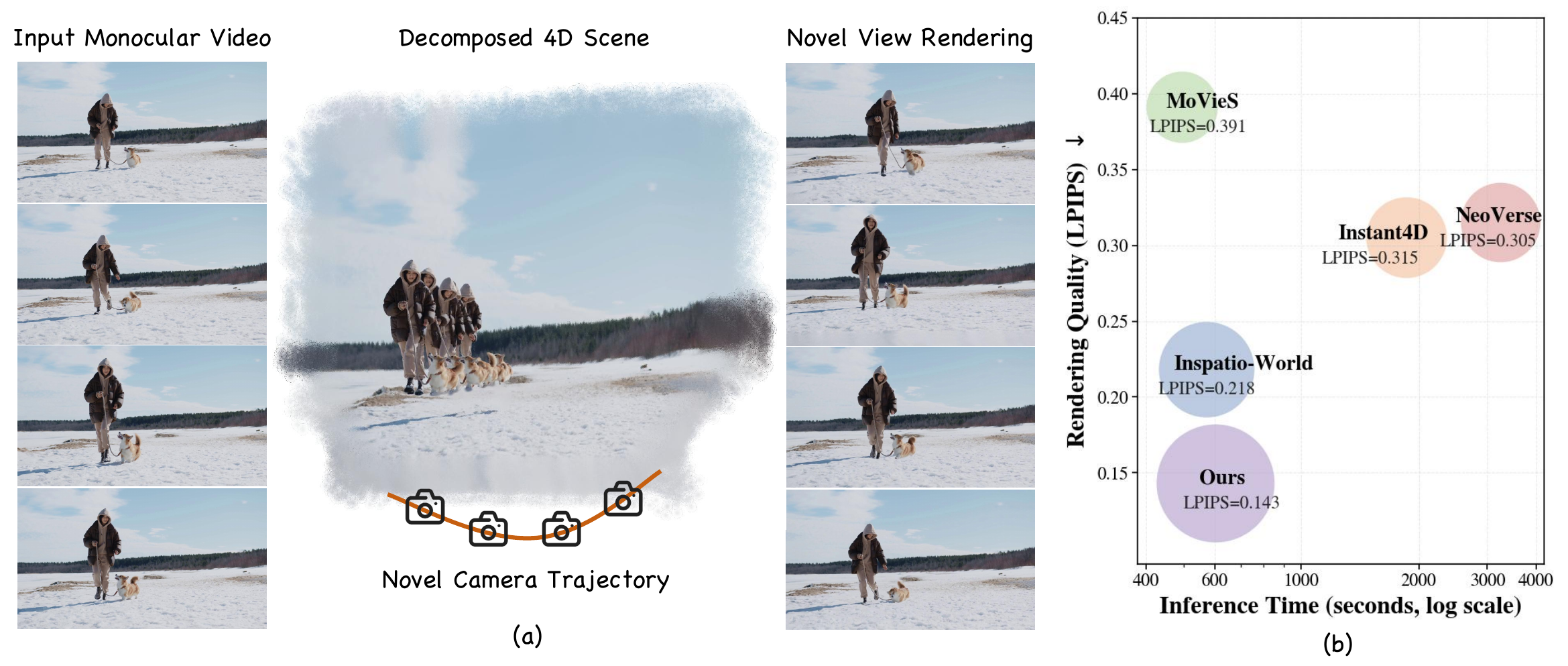}
\captionsetup{hypcap=false}
\captionof{figure}{\textbf{Part(a): Monocular 4D Scene Reconstruction.} Given a monocular video input (left), Mono4D constructs a coherent background Gaussian Splatting and a temporally evolving dynamic 3DGS sequence from per-frame predictions of the feedforward 3DGS backbone (middle), enabling real-time nearby novel view synthesis for dynamic scenes (right). \textbf{Part(b):} Bubble chart for comparison with the existing approaches. Note that bubble size is inversely proportional to the LPIPS value.}
\captionsetup{hypcap=true}
\label{fig:teaser}
\end{strip}

\begingroup
\renewcommand{\thefootnote}{}
\footnotetext{$\ast$: Work done during an internship at vivo.}
\footnotetext{$\dagger$: Corresponding author.}
\endgroup

\input{sec/0_abstract}    
\input{sec/1_intro}

\input{sec/2_related}

\input{sec/3_method}

\input{sec/4_exp}

\section{Conclusion}
We present Mono4D, a framework that lifts 3D reconstruction models for temporally coherent 4D monocular reconstruction without extra training or optimization. Unlike existing methods that either demand per-scene optimization or suffer from inherent 2D constraints within video generation models, Mono4D supports any feedforward 3DGS backbone and adopts a geometry-aligned temporal Gaussian consolidation paradigm. By cross-frame alignment, feature matching and spatial fusion, our method mitigates temporal inconsistency and geometric drift when feedforward 3D models are directly applied to dynamic scenes.
We further introduce a boundary-aware Gaussian assignment strategy to correct coarse Gaussians' positions and suppress edge artifacts around fine structures. We also propose motion-aware spatiotemporal Gaussian encoding, which exploits spatial sparsity and temporal redundancy to yield compact 4D representations for memory-efficient novel view rendering.
Extensive experiments on NVS benchmarks demonstrate that Mono4D outperforms existing methods in visual fidelity, temporal coherence and inference efficiency. Our framework is compatible with any feedforward 3DGS model, demonstrating the generalizability of our paradigm.

\clearpage
\section*{AI-Assisted Statement}
During this work, large language models assisted in experimental design and code prototyping.
Large language models were also used to refine manuscript wording, improve readability, and structure the research narrative.
However, none of the core algorithmic designs, technical insights, experimental validations, or final conclusions were directly produced by large language models.
All AI‑suggested code drafts and text outputs were thoroughly inspected, modified, and validated by the authors, who take full responsibility for all claims and content in this paper.

{
    \small
    \bibliographystyle{ieeenat_fullname}
    \bibliography{main}
}

\clearpage
\appendix
\input{sec/suppl}


\end{document}

%% file: sec/preamble.tex
\usepackage{cuted} 

\usepackage{currfile} 

\usepackage{caption} 

%% file: sec/0_abstract.tex
\begin{abstract}
Monocular 4D scene reconstruction is a challenging yet important task for immersive 3D applications. 
Existing optimization-based methods require multi-view inputs and costly per-scene optimization, while camera-controlled video generation methods lack explicit 3D representations and demand repeated inference for new camera trajectories; 
yet recent feedforward 3D reconstruction models perform well on static scenes but suffer from severe geometric and inter-frame inconsistencies when handling dynamic scenes. To address these challenges, we introduce \textbf {Mono4D}, a framework built upon a \textbf {geometry-aligned temporal Gaussian consolidation reconstruction paradigm} that lifts single-image feedforward 3DGS models to monocular videos of dynamic scenes without additional 4D training or per-scene optimization, enabling efficient nearby novel view rendering. 
Given a monocular video, Mono4D first estimates the camera poses and obtains frame-wise 3DGS predictions from the feedforward backbone, then aligns these per-frame Gaussian primitives into a shared world coordinate via geometry alignment and cross-frame correspondence. Background Gaussians from different frames are aggregated into a globally coherent background representation via spatial fusion, while foreground components are modeled as temporally indexed Gaussian sequences. A boundary-aware Gaussian assignment strategy is adopted to reduce edge artifacts near fine structures.
We further propose a motion-aware spatiotemporal Gaussian encoding scheme leveraging spatial sparsity and temporal motion redundancy through Gaussian pruning, cluster-level motion encoding, and residual coding for a compact 4D scene representation.
Extensive experiments on novel view synthesis benchmarks demonstrate that Mono4D achieves superior performance on monocular 4D scene reconstruction compared with existing approaches, in terms of both visual fidelity and inference efficiency. Our project website is published at \url{https://muses0229.github.io/mono4d}.
\end{abstract}

%% file: sec/1_intro.tex
\section{Introduction}

Monocular 4D scene reconstruction enables free-viewpoint interactive exploration of dynamic scenes and supports the generation of spatiotemporally consistent content along novel camera trajectories. It serves as a critical technology for immersive virtual reality and 3D content creation.

Early advances in 4D dynamic scene reconstruction are driven by per-scene optimization-based neural rendering methods~\cite{park2021nerfies, feng2023sls4d, yang2023deformable, wu20244d, lee2024ex4dgs, sun20243dgstream, liu2025modgs, park2025splinegs, lin2025zero}, which are built primarily upon NeRF~\cite{mildenhall2021nerf} or 3D Gaussian Splatting~\cite{kerbl20233d}, achieving decent rendering quality on standard benchmarks. Video diffusion models then emerge as another promising paradigm: one branch reconstructs 3D geometry and uses diffusion models to inpaint occluded regions~\cite{yang2026neoverse, zhou2026uniworld, cao2026freeorbit4d, inspatio-world, song2026taming, lin2026vista4d}, while another conditions diffusion models directly on camera poses~\cite{bai2025recammaster, li2026cameraanything, park2025redirector, paliwal2026reshoot}. Recently, feedforward 3D reconstruction models enable single-pass 3D prediction from images or videos~\cite{depthanything3, wang2026infinisplat, mescheder2026sharp, li2026querysplat, xu20254dgt, chen20254dnex}. They can produce explicit 3D representations, inspiring feedforward 4D methods~\cite{xu20254dgt, lin2026movies, bahmani2026lyra, hu2025vggt4d, litman2026lift4d} that aim to predict scene geometry and motion directly from monocular video inputs.

Despite these developments, existing paradigms still suffer from notable limitations. Optimization-based methods require dense, synchronized multi-view inputs~\cite{yoon2020novelviewsynthesisdynamic, li2022neural}; visible artifacts arise, such as floating Gaussians and motion distortions under the monocular setting. Diffusion-based methods lack explicit 3D representations and require separate inference for each new camera trajectory, with temporal inconsistency and high computational cost. Current feedforward approaches also struggle with dynamic scenes: while they achieve decent quality from single-image inputs, transferring them to videos yields severe inter-frame inconsistency. 
These challenges motivate us to explore whether feedforward 3D models can be zero-shot adapted to 4D scenarios with no additional training and minimal degradation. We summarize the key properties of representative 4D novel view synthesis paradigms in Tab.~\ref{tab:capability_compare}.

To address these limitations, we propose Mono4D, a monocular 4D reconstruction framework for dynamic novel view rendering. Given a feedforward 3D model that predicts single-image 3D Gaussians, Mono4D applies this backbone to video inputs, lifting single-image 3D reconstruction to coherent 4D scene modeling. The core of Mono4D is a geometry-aligned temporal Gaussian consolidation reconstruction paradigm. 
Built upon per-frame 3DGS predictions from the 3DGS backbone, we align Gaussians across frames into a globally geometrically consistent space with geometry alignment and cross-frame correspondence. Combined with static-dynamic separation, we construct a shared background scene and a time-indexed dynamic sequence by aggregating Gaussians from different frames through spatial fusion. A boundary-aware Gaussian assignment strategy is further introduced to refine the edge of Gaussian positioning.
In addition, we design a motion-aware spatiotemporal Gaussian encoding scheme to efficiently compress dynamic Gaussian sequences by leveraging inherent spatial sparsity and temporal motion redundancy. This produces a compact 4D scene that enables lightweight and efficient real-time novel view rendering. 
Overall, our framework enables efficient, high-fidelity adaptation of the feedforward 3DGS backbone to 4D scenarios without additional training.

We perform extensive experiments on multi-view dynamic benchmarks spanning real-world and synthetic data, demonstrating that Mono4D outperforms existing approaches in visual fidelity and temporal consistency, as illustrated in Fig.~\ref{fig:teaser}. Mono4D also differs from monocular dynamic 3DGS methods~\cite{park2025splinegs,liu2025modgs,luo2026instant4d}, which rely on per-scene optimization and are severely under-constrained for monocular inputs and prone to degenerate geometry, while Mono4D enables zero-shot reconstruction. Our framework is compatible with any feedforward 3DGS backbone~\cite{mescheder2026sharp, wang2026infinisplat, li2026querysplat, hu2026infinisplatv2}, and its 4D reconstruction performance readily improves as the underlying feedforward 3DGS model advances, highlighting the generality of our paradigm. Overall, our work makes the following contributions:
\begin{itemize}[itemsep=-.1em, topsep=0pt, leftmargin=*]
    \item We propose Mono4D, a novel geometry-aligned temporal Gaussian consolidation framework that organizes independent Gaussian predictions across frames into a shared world-space background and temporally indexed dynamic representations, enabling feedforward 3D models to be lifted for coherent 4D scene reconstruction without additional training or per-scene optimization.
    \item We introduce cross-frame geometry alignment via dense feature matching, boundary-aware Gaussian assignment, and spatial fusion techniques that effectively mitigate temporal inconsistency and geometric drift while achieving accurate static-dynamic separation.
    \item We develop a motion-aware spatiotemporal Gaussian encoding scheme that exploits spatial sparsity and temporal redundancy to yield compact 4D representations, enabling efficient novel view rendering with superior fidelity and temporal coherence. Extensive experiments demonstrate that our method achieves superior performance in visual fidelity, temporal consistency, and inference efficiency compared with existing methods.
\end{itemize}

\begin{table*}[t]
\centering
\caption{\textbf{Capability comparison.} Core feature comparison across existing 4D NVS paradigms.}
\renewcommand{\arraystretch}{1}
\begin{tabular}{l cccc}
\toprule
\textbf{Capability}
& \makecell[c]{Camera-controlled\\video generation}
& \makecell[c]{Per-scene\\optimization}
& \makecell[c]{Feedforward\\3D/4D model}
& \textbf{Ours} \\
\midrule
Reconstructed 3D/4D representation & $\times$ & $\checkmark$ & $\checkmark$ & $\checkmark$ \\
Monocular video input only          & $\checkmark$ & $\times$ & $\checkmark$ & $\checkmark$ \\
Dynamic novel view rendering        & $\times$ & $\checkmark$ & $\times$ & $\checkmark$ \\
\bottomrule
\end{tabular}
\label{tab:capability_compare}
\end{table*}

%% file: sec/2_related.tex
\section{Related Work}
\label{sec:related_work}
\inlinesection{Optimization-based Novel View Synthesis.}
3DGS~\cite{kerbl20233d} enables fast rendering with its explicit representation, spurring widespread research into dynamic 3DGS modeling, such as deformation-based methods~\cite{yang2023deformable, wu20244d, shao2023tensor4d, bae2024per}, 
basis motion encoding~\cite{li2023spacetime, lin2023gaussian}, and motion clustering for compact representations~\cite{feng2023sls4d, huang2024sc-gs}.
Instant4D~\cite{luo2026instant4d} achieves rapid 4D Gaussian reconstruction, SplineGS~\cite{park2025splinegs} models dynamic Gaussians via a motion-adaptive spline mechanism, and MoDGS~\cite{liu2025modgs} integrates depth priors into reconstruction. 
However, most of them require synchronous multi-view inputs, 
and perform poorly on in-the-wild monocular videos with limited generalization.

\noindent\inlinesection{Camera-conditioned video generation.}
Camera-controlled video generation has two main routes for novel view synthesis. The first route~\cite{ren2025gen3c, yang2026neoverse, cao2026freeorbit4d, inspatio-world, depthdirector, yu2025trajectorycrafter, lin2026vista4d} uses a 3D foundation model~\cite{wang2025vggt, wang2026vggt, depthanything3, keetha2026mapanything} to reconstruct the input video, then renders along target camera trajectories and fills missing content via video generation models~\cite{blattmann2023stablevideodiffusionscaling, yang2024cogvideox, kong2024hunyuanvideo, wan2025}. The second route~\cite{bai2025recammaster, li2026cameraanything, he2025cameractrliidynamicscene, park2025redirector, li2026adaviewplanner} feeds camera parameters into diffusion models as control signals via implicit embeddings, such as Plücker embeddings~\cite{sitzmann2021lfns} or ControlNet~\cite{zhang2023adding}. 
However, these methods ultimately lack explicit 3D representations, thus requiring separate inference for each new camera trajectory and producing inconsistent outputs.

\noindent\inlinesection{Feedforward 3D reconstruction.} Feedforward 3D reconstruction models represented by VGGT~\cite{wang2025vggt} can estimate depth, point maps, and camera parameters.
These methods~\cite{wang2026vggt, depthanything3, wang2026pi, keetha2026mapanything, liu2025worldmirror} achieve decent reconstruction quality on static scenes but cannot handle dynamic scenarios.
Some approaches~\cite{mescheder2026sharp, wang2026infinisplat, li2026querysplat} support small-angle view wandering from a single image, 
yet directly transferring them to dynamic scenes yields severe inter-frame inconsistency. 
Some 4D reconstruction works~\cite{lu2026track4world, hu2025vggt4d, zhang2026efficiently, lin2026sm4rt, gao2026dyntrace, huang2026thinking, litman2026lift4d} jointly model geometry and motion for dynamic scenes. Lyra~\cite{bahmani2026lyra} achieves 3DGS generation via self-distillation from a video diffusion model. 4DGT~\cite{xu20254dgt} trains a 4D Gaussian Transformer on monocular videos; MoVieS~\cite{lin2026movies} adds motion modeling to 4DGS generation, and BulletTimer~\cite{ren2026feed} delivers feedforward bullet-time reconstruction for dynamic scenes. 


%% file: sec/3_method.tex
\section{Method}
\label{method}
\begin{figure*}[t]
\centering
\includegraphics[width=\textwidth]{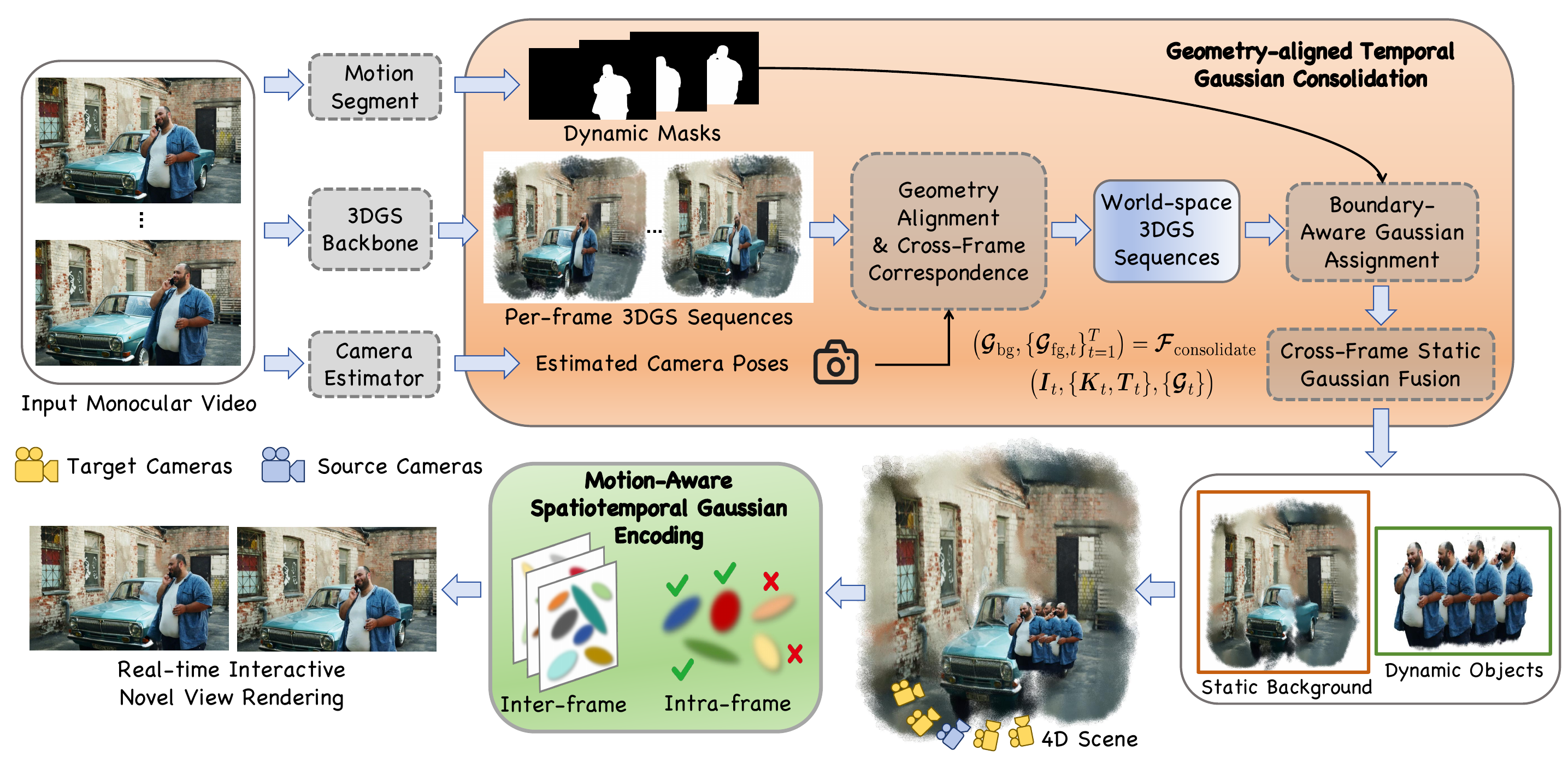}
\caption{\textbf{Overview of Mono4D.} Starting with a monocular video, we first estimate dynamic masks and camera poses. 
With per-frame 3DGS obtained via a feedforward backbone, our geometry-aligned temporal Gaussian consolidation fuses independent per-frame Gaussians into a globally coherent representation, forming unified background and foreground sequences while refining Gaussian locations via boundary-aware Gaussian assignment.
We further introduce motion-aware spatiotemporal Gaussian encoding to reduce intra-frame and inter-frame redundancy within the dynamic Gaussian sequence, enabling novel view rendering of the 4D scene.
}
\label{fig:pipeline}
\end{figure*}

An overview of Mono4D is shown in Fig.~\ref{fig:pipeline}. Our goal is to reconstruct a 4D dynamic scene from monocular video. We first introduce the feedforward 3DGS model in Sec.~\ref{preliminary}, then present our geometry-aligned temporal Gaussian consolidation in Sec.~\ref{dyn_recon}, consists of geometry alignment cross-frame correspondence, boundary-aware Gaussian assignment, and static Gaussian fusion, and describe motion-aware spatiotemporal Gaussian encoding in Sec.~\ref{gs-compression}.

\vspace{2em}

\subsection{Preliminary: Feedforward Gaussian Splatting}
\label{preliminary}
Our method builds upon Sharp~\cite{mescheder2026sharp}, a representative feed-forward 3DGS model. It takes an RGB image $\mathbf{I} \in \mathbb{R}^{3 \times H \times W}$ as input and outputs a set of 3DGS primitives $\mathbf{G} \in \mathbb{R}^{K \times N}$. 
First, the image encoder produces intermediate features, and the depth decoder predicts the depth map:
\begin{equation}
(\mathbf{f}_i)_{i \in \{1, \dots, 4\}} = \varphi_\text{enc}(\mathbf{I}), \quad
\mathbf{\hat{D}} = \varphi_\text{dec}\big((\mathbf{f}_i)_{i \in \{1, \dots, 4\}}\big)
\end{equation}
Sharp employs a two-layer depth representation \(\mathbf{\hat{D}} \in \mathbb{R}^{2 \times H \times W}\), where the first layer models visible surfaces and the second represents occluded regions.
The predicted depth map is fed into a depth adjustment module, which yields the refined depth $\mathbf{\bar{D}}$ by alleviating the scale ambiguity.
Then a set of base Gaussians $\mathbf{G}_0$ is initialized using the adjusted two-layer depth map $\mathbf{\bar{D}} \in \mathbb{R}^{2 \times H \times W}$ together with the input image $\mathbf{I} \in \mathbb{R}^{3 \times H \times W}$. A Gaussian decoder further refines all Gaussian attributes:
\begin{equation}
    \Delta\mathbf{G} = \varphi_\text{gauss}\left((\mathbf{f}_i)_{i \in \{1, \dots, 4\}}, \mathbf{I}\right).
\end{equation}
The final Gaussian attributes $\mathbf{G} \in \mathbb{R}^{K \times 2 \times H' \times W'}$ are produced by the Gaussian composer, which takes the base Gaussians $\mathbf{G}_0 \in \mathbb{R}^{K \times 2 \times H' \times W'}$ and Gaussian refinements $\Delta\mathbf{G} \in \mathbb{R}^{K \times 2 \times H' \times W'}$ as inputs. The composition is performed via an attribute-specific activation function with a corresponding scale factor. Benefiting from this Gaussian attribute regression pipeline, high-resolution novel view synthesis is feasible in this purely feedforward framework.

\subsection{Geometry-aligned Temporal Gaussian Consolidation}
\label{dyn_recon}

Recently, feedforward models have generated high-quality 3D representations from single images. However, directly extending them to monocular videos is challenging. Per-frame Gaussians lie in separate local spaces, suffering from scale inconsistency, redundant structures and ambiguous static-dynamic assignment. Naive aggregation cannot form coherent 4D scenes and causes duplicated surfaces, floaters and temporal artifacts.
The core challenge is building a shared geometry from independent per-frame Gaussians while retaining dynamic content, which involves three coupled tasks: aligning Gaussians into a unified space, selecting reliable static Gaussians, and fusing cross-frame observations for a consistent scene. To this end, we propose this consolidation paradigm, which unifies geometric alignment, boundary-aware Gaussian assignment and cross-frame spatial fusion within a single pipeline.

Given a monocular video \(\{\mathbf{I}_t\}_{t=1}^T\), we first estimate camera intrinsics and extrinsics \(\{\mathbf{K}_t, \mathbf{T}_t\}_{t=1}^T\) via a camera estimator. Meanwhile, a frozen feedforward 3DGS backbone predicts Gaussian primitives for each frame:
\begin{equation}
\mathcal{G}_t = F_{\text{3DGS}}(\mathbf{I}_t) = \{\mathbf{g}_{t,i}\}_{i=1}^{N_t}
\end{equation}
Each Gaussian \(\mathbf{g}_{t,i} = (\mathbf{p}_{t,i}, \mathbf{c}_{t,i}, \mathbf{s}_{t,i}, \mathbf{r}_{t,i}, \alpha_{t,i})\) is parameterized by its 3D position, color, scale, rotation and opacity. Our goal is to organize these per-frame predictions into a structured 4D representation:
\begin{equation}
\mathcal{G}_{4D} = \{\mathcal{G}_{\text{static}}, \{\mathcal{G}_{\text{dynamic}}(t)\}_{t=1}^T\}
\end{equation}
where \(\mathcal{G}_{\text{static}}\) denotes the shared background scene aggregated across frames, and \(\mathcal{G}_{\text{dynamic}}\) preserves the foreground dynamic content. We adopt VGGT-\(\Omega\)~\cite{wang2026vggt} for camera estimation, and Sharp~\cite{mescheder2026sharp} as our feedforward 3DGS backbone.

\subsubsection{Geometry Alignment Cross-Frame Correspondence}
Per-frame predictions from the 3DGS backbone exhibit inter-frame scale inconsistency and are misaligned to estimated camera poses.
To build a unified spatial reference, we estimate sequence-level similarity transforms to align per-frame Gaussians accordingly. Specifically, we cast this alignment as a Sim(3) estimation problem:
\begin{equation}
(\mathbf{s}, \mathbf{R}_{\text{sim}}, \mathbf{t}_{\text{sim}}) = \argmin_{\mathbf{s}, \mathbf{R}, \mathbf{t}} \sum_{i=1}^{N_p} \left\| \mathbf{s}\mathbf{R}\mathbf{p}_i + \mathbf{t} - \mathbf{p}_i^{\text{CP}} \right\|_2^2
\end{equation}
where \(\mathbf{p}_i\) denotes the 3D point from feedforward depth prediction, and \(\mathbf{p}_i^\mathrm{cp}\) is its counterpart under the estimated camera trajectory. This similarity transform simplifies to global scale correction: \(\mathbf{R}_\mathrm{sim} = \mathbf{I}\), \(\mathbf{t}_\mathrm{sim} = \mathbf{0}\). The scale factor \(s\), computed once per sequence as the median of dense per-pixel depth ratios, is solved in closed form without initialization or sparse correspondences and is robust to depth prediction failures and far-plane degradation.
We then apply this transform to map Gaussian centers from local camera coordinates to the shared world frame:
\begin{equation}
\mathbf{p}_{t,i}^{w} = \mathbf{s}\, \mathbf{R}_{\text{sim}}\, \mathbf{R}_{\text{cam},t}\, \mathbf{p}_{t,i}^{c} + \mathbf{t}_{\text{sim}} + \mathbf{t}_{\text{cam},t}
\end{equation}
where $\mathbf{R}_{\text{cam},t}$ and $\mathbf{t}_{\text{cam},t}$ denote the rotation and translation components of the estimated extrinsic matrix. The transformed Gaussian covariance is computed as
$\boldsymbol{\Sigma}_i^{w} = \mathbf{s}^2\, \mathbf{R}_{\text{sim}}\, \mathbf{R}_{\text{cam},t}\,
\boldsymbol{\Sigma}_i^{c}\, \mathbf{R}_{\text{cam},t}^{\top} \mathbf{R}_{\text{sim}}^{\top}$.
Beyond coordinate alignment, establishing correspondences across different observations is also critical for identifying scene structures shared across time. We therefore adopt LoMa~\cite{nordstrom2026loma} to obtain dense feature correspondences between video frame pairs: 
\begin{equation}
\{\mathbf{k}_t^{(m)}, \mathbf{k}_{t'}^{(m)}\}_{m=1}^M = \text{LoMa}\left(\mathbf{I}_t, \mathbf{I}_{t'};
\theta_{\text{loma}}\right)
\end{equation}
where $\mathbf{k}_t^{(m)}$ and $\mathbf{k}_{t'}^{(m)}$ denote the matched keypoints from frame $t$ and frame $t'$, respectively. For each Gaussian within the static region of frame $t$, we associate its projected center with the nearest matched keypoint and retrieve the corresponding keypoint in frame $t'$. The matched observations are then back-projected into the shared world coordinate system to build cross-frame spatial associations.


\subsubsection{Boundary-Aware Gaussian Assignment}
Not all aligned Gaussians support cross-frame fusion. Static backgrounds are shared across frames, while moving objects require time-varying representations. Misassigning dynamic Gaussians to the static background introduces ghosting, redundant structures and floaters. Accurate static-dynamic assignment is critical for the shared background.

We feed the video into a dynamic segmentation model to get raw motion masks \(\mathbf{M}_{\text{raw},t} \in \{0,1\}^{H\times W}\), which we further refine into \(\mathbf{M}_t\). With refined masks, we assign each Gaussian to static or dynamic subsets by projecting its center onto the image plane via $(u_i, v_i) = \pi(\mathbf{K}_t, \mathbf{T}_t, \mathbf{p}_i)$, where \(\pi\) denotes the perspective projection function. The Gaussian set is then partitioned as:
\begin{equation}
\mathcal{G}_t^d = {\mathbf{g}_i \mid \mathbf{M}_t(u_i, v_i) > \tau_m},\quad \mathcal{G}_t^s = {\mathbf{g}_i \mid \mathbf{M}_t(u_i, v_i) \leq \tau_m}
\label{eq:gauss_assign}
\end{equation}
where $\tau_m=0.5$ is the assignment threshold, and $\mathcal{G}_t^d$, $\mathcal{G}_t^s$ are the dynamic and static Gaussian subsets. Each frame is accordingly decomposed into foreground and background: $\mathbf{I}_t^f = \mathbf{I}_t \odot \mathbf{M}_t;\quad \mathbf{I}_t^b = \mathbf{I}_t \odot (\mathbf{1} - \mathbf{M}_t)$, with $\odot$ representing element-wise multiplication.

Since coarse masks miss fine structures such as hair strands, clothing edges and motion-blurred regions, letting foreground Gaussians pollute the static background. We use VideoMaMa~\cite{lim2026videomama} for video matting to refine raw masks: $\mathbf{M}_{\text{refine},t} = \text{Matting}(\mathbf{I}_t, \mathbf{M}_{\text{raw},t}), \quad \mathbf{M}_{\text{refine},t} \in [0,1]^{H\times W}$.
The output alpha matte yields sharper foreground boundaries. To handle motion blur and ambiguous boundaries, we binarize the refined mask with \(\tau_m\) and dilate foreground regions via \(k\times k\) max-pooling:
\begin{equation}
\mathbf{M}_{\text{pool},t}(u,v) = \max_{(i,j)\in \mathcal{N}_k(u,v)} \mathbf{M}_{\text{bin},t}(i,j)
\end{equation}
where \(\mathbf{M}_{\text{bin},t}\) is the thresholded mask and \(\mathcal{N}_k(u,v)\) the pooling neighborhood.
A projected 3D Gaussian spans multiple pixels, so center-only assignment fails to capture its relation to dynamic boundaries. We instead compute its coverage ratio over the dilated dynamic mask:
\begin{equation}
w_i = \frac{\int_{\Omega_i} \mathbf{M}_{\text{pool},t}(x)\, \mathcal{G}_i(x) \,dx}{\int_{\Omega_i} \mathcal{G}_i(x) \,dx}
\label{eq:overlap_weight}
\end{equation}
where \(\mathcal{G}_i(x)\) is the Gaussian’s 2D projected footprint and \(\Omega_i\) its support region. This ratio measures overlap with the dynamic foreground, providing cues for ambiguous boundary assignments.
We further filter unreliable background Gaussians whose projected centers lie near dynamic boundaries:
\begin{equation}
\mathcal{G}_t^{s,\text{filt}} = \big\{\mathbf{g}_i \in \mathcal{G}_t^s \,\big|\, d\big(\pi(\mathbf{K}_t,\mathbf{p}_i), \partial\mathbf{M}_t\big) > \delta_b\big\}
\label{eq:filter_bg_gauss}
\end{equation}
where $d$ denotes the distance to the dynamic boundary, and $\delta_b=5$ pixels.
We adopt GMOS~\cite{xie2026gmos} to predict motion masks. Refined masks guide static-dynamic Gaussian assignment, and boundary filtering removes contaminated static Gaussians before fusion. This integration suppresses foreground artifacts in the shared static representation.

\subsubsection{Cross-Frame Static Gaussian Fusion}

Aligned static Gaussians lie within the shared world coordinate space, yet they contain redundant structures and inconsistent attributes. We fuse these static Gaussians through voxel-based spatial aggregation. Let $\mathcal{G}_t^{w,s,\text{filt}}$ denote the set of static Gaussians of frame $t$ transformed into the world coordinate system; the shared static scene is constructed as:
\begin{equation}
\mathcal{G}_{\text{static}} = \text{VoxelFusion}\left( \bigcup_{t=1}^{T} \mathcal{G}_t^{w,s,\text{filt}} \right)
\label{eq:voxel_fusion}
\end{equation}
The fusion groups overlapping Gaussians into uniform voxels of edge length $\delta_v=0.05\,\text{m}$. Each static Gaussian is assigned to its voxel by $\mathbf{v}_{xyz} = \left\lfloor \mathbf{p}_{t,i}^w / \delta_v \right\rfloor$. For each occupied voxel, we aggregate contained Gaussians into a representative one: position, color and opacity use opacity-weighted averaging; scale takes the maximum value inside the voxel; and rotation adopts that of the most opaque Gaussian. And we apply three filters to exclude unreliable observations from the fused background: voxels require support from at least $n_{\text{min}}=2$ frames, aggregated opacity above $\tau_{\text{opacity}}=0.1$, and Gaussian scale below $\tau_{\text{scale}}=1.0\,\text{m}$.

Finally, per-frame Gaussians are decomposed into a shared static background and a dynamic Gaussian sequence. This resolves geometric and temporal inconsistencies of per-frame reconstruction without dedicated 4D training or per-scene optimization.

\begin{figure*}[t]
\centering
\includegraphics[width=0.98\textwidth]{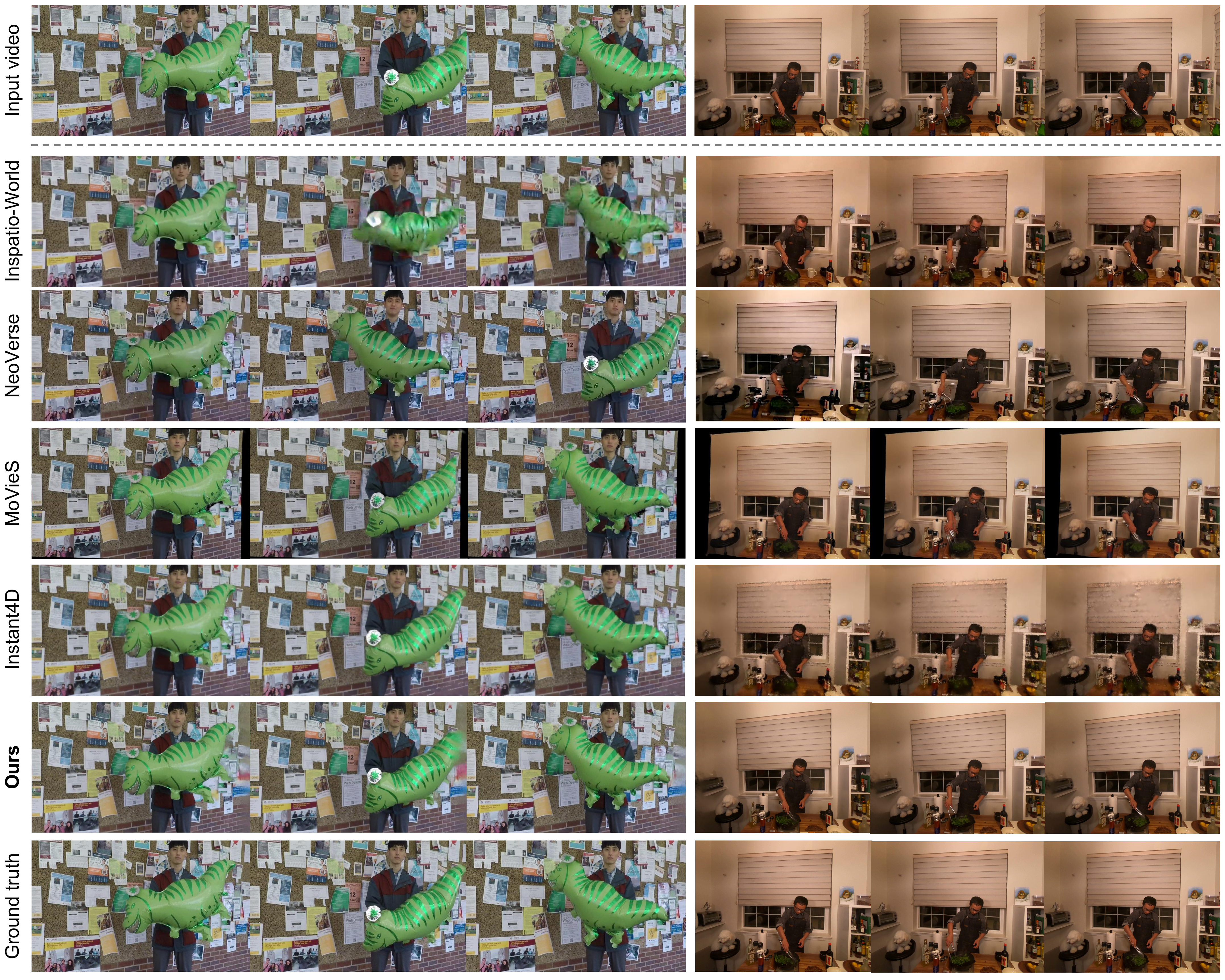}
\caption{Qualitative Comparison on Neural-3D-Video and NVIDIA-Dynamic-Scene datasets.}
\label{fig:neural-3d-nvda-dyn-main}
\end{figure*}

\begin{table*}[t]
\centering
\caption{Quantitative results on Neural-3D-Video and NVIDIA-Dynamic-Scene datasets. The
\colorbox{tab_first}{\strut best} and \colorbox{tab_second}{\strut second-best} results in each column are highlighted.}

\setlength{\tabcolsep}{2pt}
\renewcommand{\arraystretch}{1}
\begin{tabular}{l ccccc ccccc}
\toprule
\multirow{2}{*}{\textbf{Method}}
& \multicolumn{5}{c}{\textbf{Neural‑3D‑Video}}
& \multicolumn{5}{c}{\textbf{NVIDIA‑Dynamic‑Scene}} \\
\cmidrule(lr){2-6} \cmidrule(lr){7-11}
& \textbf{PSNR~$\uparrow$} & \textbf{SSIM~$\uparrow$} & \textbf{LPIPS~$\downarrow$} & \textbf{T‑LPIPS~$\downarrow$} & \textbf{DISTS~$\downarrow$}
& \textbf{PSNR~$\uparrow$} & \textbf{SSIM~$\uparrow$} & \textbf{LPIPS~$\downarrow$} & \textbf{T‑LPIPS~$\downarrow$} & \textbf{DISTS~$\downarrow$} \\
\midrule
Inspatio‑World
& 18.28 & 0.667 & 0.218 & \cellcolor{tab_second}{0.106} & 0.143
& 15.58 & 0.469 & 0.374 & 0.282 & 0.128 \\
NeoVerse
& 17.05 & 0.549 & 0.305 & 0.336 & 0.196
& 19.52 & 0.689 & 0.116 & 0.147 & 0.099 \\
MoVieS
& 16.55 & 0.437 & 0.391 & 0.179 & 0.228
& 18.18 & 0.647 & \cellcolor{tab_second}{0.079} & 0.129 & \cellcolor{tab_second}{0.062} \\
Instant4D
& 19.86 & 0.684 & 0.315 & 0.196 & 0.246
& \cellcolor{tab_first}{20.28} & \cellcolor{tab_first}{0.716} & 0.128 & 0.159 & 0.084 \\
\midrule
Ours
& \cellcolor{tab_first}{21.30} & \cellcolor{tab_first}{0.719} & \cellcolor{tab_first}{0.143} & \cellcolor{tab_first}{0.068} & \cellcolor{tab_first}{0.051}
& \cellcolor{tab_second}{20.19} & \cellcolor{tab_second}{0.697} & \cellcolor{tab_first}{0.068} & \cellcolor{tab_first}{0.051} & \cellcolor{tab_first}{0.054} \\
Ours(InfiniSplat)
& \cellcolor{tab_second}{20.15} & \cellcolor{tab_second}{0.692} & \cellcolor{tab_second}{0.173} & 0.148 & \cellcolor{tab_second}{0.135}
& 18.54 & 0.663 & 0.094 & \cellcolor{tab_second}{0.087} & 0.073 \\
\bottomrule
\end{tabular}
\label{tab:neural-3d_and_nvda-dyn_main_tab}
\end{table*}

\subsection{Motion-Aware Spatiotemporal Gaussian Encoding}
\label{gs-compression}
While spatial fusion removes static cross-frame redundancy, dynamic foregrounds retain redundant Gaussian attributes and temporal motion information. We address this via intra-frame pruning and inter-frame canonical motion encoding for a compact dynamic Gaussian representation.

\noindent\textbf{Intra-frame Importance-Aware Gaussian Pruning.} For each frame $t$, we compute an importance score for each Gaussian by combining opacity and spatial scale. Specifically, the importance of Gaussian $i$ is defined as:
\begin{equation}
\eta_i = \alpha_i \cdot \bar{\mathbf{s}}_i, \quad \bar{\mathbf{s}}_i = \frac{1}{3}\sum_{j=1}^{3} e^{s_{i,j}}
\end{equation}
where $\alpha_i$ is the sigmoid‑activated opacity and $e^{s_{i,j}}$ is the $j$-th scale axis after exponentiation. We retain the top‑$r$ fraction of Gaussians ranked by importance, where $r$ denotes the Gaussian retention ratio:
\begin{equation}
\mathcal{G}_d^{t,\text{pruned}} = \left\{\mathbf{g}_i \in \mathcal{G}_d^t \mid \eta_i \geq \tau_r\right\}
\end{equation}
where $\tau_r$ is the $(1-r)$-th quantile of importance scores, and we set $r=0.6$ in practice.

\noindent\textbf{Canonical Gaussian Motion Encoding.}
To exploit temporal redundancy across frames, we construct a canonical Gaussian representation through spatial motion clustering. We designate frame $0$ as the canonical frame and perform K-means clustering on the positions of its foreground Gaussians \(\{\mathbf{g}_i^0 \in \mathcal{G}_d^{0,\text{pruned}}\}\), with centroids initialized by uniform sampling to obtain \(K = 64\) canonical clusters. Frame $0$ acts only as a spatial anchor, so selecting a non-optimal canonical frame increases the residual magnitude but does not invalidate the reconstruction:
\begin{equation}
\begin{aligned}
\mathcal{C} &= \{C_k\}_{k=1}^{K}, \\
C_k &= \left\{\mathbf{g}_i^0 \,\big|\, \|\mathbf{p}_i^0 - \boldsymbol{\mu}_k\|_2 < \|\mathbf{p}_i^0 - \boldsymbol{\mu}_j\|_2,\; \forall j \neq k\right\}
\end{aligned}
\end{equation}
where $\mathcal{C}, C_k, \mathbf{g}_i^0, \mathbf{p}_i^0, \boldsymbol{\mu}_k, j$ denote the set of all canonical clusters, the $k$-th canonical cluster, the $i$-th Gaussian in the canonical frame, its 3D position, the centroid of $k$-th cluster, and cluster index, respectively.
We define the temporal association set
$\mathcal{A}_t = \{(i, j) \mid \mathbf{g}_i^0 \leftrightarrow \mathbf{g}_j^t\}$,
where $(i,j)$ matches canonical Gaussian $\mathbf{g}_i^0$ (frame $0$) to Gaussian $\mathbf{g}_j^t$ (frame $t$) established via LoMa. 
Cluster‑$k$ matched pairs are
$\mathcal{A}_{t,k} = \{(i, j) \in \mathcal{A}_t \mid k(i) = k\}$,
where $k(i)$ gives the cluster index of canonical Gaussian $i$.
We encode inter‑frame motion using cluster‑level rigid transformations; for frame $t$ and cluster $k$ we solve the weighted orthogonal Procrustes problem over matched pairs to estimate rigid alignment:
\begin{equation}
\mathbf{T}_k^t = \argmin_{\mathbf{R}_k^t, \mathbf{t}_k^t} \sum_{(i,j) \in \mathcal{A}_{t,k}} w_{ij}\, \left\|\mathbf{p}_j^t - \mathbf{R}_k^t \mathbf{p}_i^0 - \mathbf{t}_k^t\right\|_2^2
\end{equation}
where \(w_{ij}\) is the correspondence confidence weight, \(k(i)\) is the cluster index of canonical Gaussian i, \(\mathbf{R}_k^t \in \mathrm{SO}(3)\) and \(\mathbf{t}_k^t \in \mathbb{R}^3\). Gaussians in frame t are then reconstructed as \(\mathbf{p}_i^t = \mathbf{R}_{k(i)}^t \mathbf{p}_i^0 + \mathbf{t}_{k(i)}^t + \boldsymbol{\delta}_i^t\), where \(\boldsymbol{\delta}_i^t\) is the per-Gaussian residual offset. All dynamic Gaussians are pre-transformed to world coordinates, so \(\mathbf{T}_k^t\) encodes only object motion instead of camera motion.

\noindent\textbf{Frame-wise decompression for rendering.} At inference, we decompress and render frame by frame. For frame $t$, we fetch canonical Gaussians from clusters with valid activation $a_t^k=1$, apply cluster-level transformations \(\{\mathbf{T}_k^t\}\), and recover positions with per-Gaussian residuals. This frame-wise decompression scheme avoids loading the full dynamic sequence all at once, further lowering the memory consumption. Additional details of spatiotemporal Gaussian compression are shown in the Appendix.

%% file: sec/4_exp.tex
\section{Experiments}

\subsection{Datasets and evaluation metrics}
We conduct comprehensive experiments on the real-world and synthetic multi-view video benchmarks for novel view synthesis (NVS). Specifically, real-world test datasets include NVIDIA-Dynamic-Scene~\cite{yoon2020novelviewsynthesisdynamic} and Neural 3D Video~\cite{li2022neural}, while synthetic benchmark consists of StereoDataset~\cite{cui2026stereogenbench}. We use a single-view video as input and evaluate novel-view rendering at four excluded adjacent synchronized views. We adopt five quantitative metrics for evaluation: PSNR, SSIM, LPIPS~\cite{zhang2018unreasonable}, T-LPIPS~\cite{chu2020learning}, and DISTS~\cite{ding2020iqa}. PSNR and SSIM are handcrafted pixel-level and structural metrics, while LPIPS and DISTS are learned perceptual metrics, and T-LPIPS further evaluates temporal consistency across video frames.

\subsection{Baseline Comparisons}
We compare Mono4D against three types of baseline approaches. The first is per-scene optimization methods, and we select Instant4D~\cite{luo2026instant4d}. The second refers to feedforward 4D reconstruction, and we adopt MoVieS~\cite{lin2026movies}. The third includes camera-controlled video generation, with NeoVerse~\cite{yang2026neoverse} and Inspatio-World~\cite{inspatio-world} selected for evaluation. To verify the versatility of our reconstruction paradigm, we adopt InfiniSplat~\cite{wang2026infinisplat}, a feedforward single-image 3DGS method that performs surface-aligned Gaussian prediction for novel view synthesis, as an alternative feedforward 3DGS backbone for evaluation.


\begin{table}[t]
\centering
\small
\renewcommand{\arraystretch}{1}
\caption{Quantitative results on StereoDataset.}
\setlength{\tabcolsep}{3pt}
\begin{tabular}{l ccccc}
\toprule
\multirow{2}{*}{\textbf{Method}}
& \multicolumn{5}{c}{\textbf{StereoDataset}} \\
\cmidrule(lr){2-6}
& \textbf{PSNR$\uparrow$} & \textbf{SSIM$\uparrow$} & \textbf{LPIPS$\downarrow$} & \textbf{T-LPIPS$\downarrow$} & \textbf{DISTS$\downarrow$} \\
\midrule
Inspatio-World & 17.19 & 0.625 & 0.390 & 0.235 & 0.244 \\
MoVieS         & 18.74 & 0.708 & \cellcolor{tab_second}{0.235} & 0.178 & \cellcolor{tab_second}{0.154} \\
NeoVerse       & 14.25 & 0.654 & 0.527 & 0.270 & 0.186 \\
Instant4D      & \cellcolor{tab_second}{20.97} & \cellcolor{tab_second}{0.720} & 0.240 & \cellcolor{tab_second}{0.160} & 0.212 \\
\midrule
Ours & \cellcolor{tab_first}{23.68} & \cellcolor{tab_first}{0.735} & \cellcolor{tab_first}{0.059} & \cellcolor{tab_first}{0.054} & \cellcolor{tab_first}{0.046} \\
\bottomrule
\end{tabular}
\label{tab:stereo_quantitative}
\end{table}

\begin{figure*}[t]
\centering
\includegraphics[width=\textwidth]{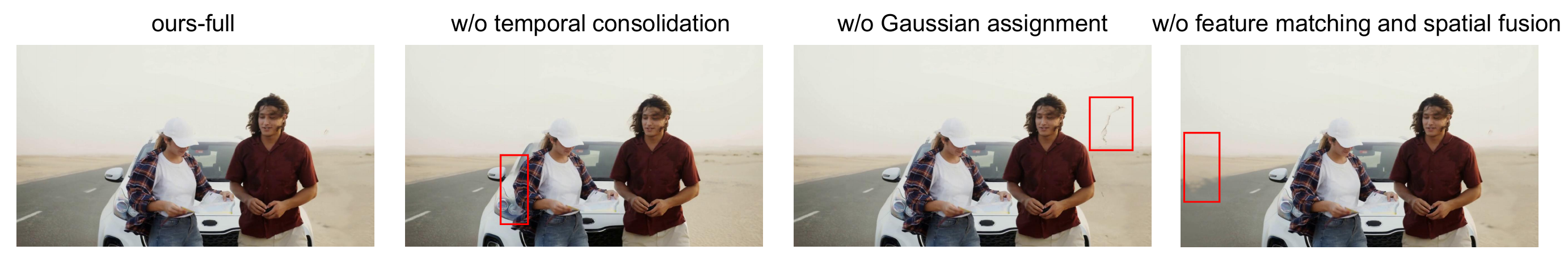}
\caption{Quantitative ablation results on Vista4D evaluation dataset.}
\label{fig:ablation}
\end{figure*}

\subsection{Qualitative Comparison}   
We visualize novel view results in Fig.~\ref{fig:neural-3d-nvda-dyn-main}. The first row shows input frames, middle rows present novel view outputs of different methods, and the last row is ground truth. NeoVerse and Inspatio-World suffer from degraded textures and temporal inconsistencies relative to the input video owing to the inherent randomness of the generative pipeline. MoVieS fails to recover textures within occluded regions and produces distorted moving objects. Instant4D suffers from severe texture degradation and tends to produce heavily blurred textures across the reconstructed scene. In contrast, Mono4D faithfully reconstructs the 4D scene and produces high-fidelity renderings with superior detail, while preserving temporal consistency across nearby novel views. More visualizations are provided in the Appendix, and we encourage readers to check our supplementary materials for more visually compelling video results.

\begin{table}[t]
\centering
\small
\renewcommand{\arraystretch}{1}
\caption{Ablation study on motion-aware spatiotemporal Gaussian encoding.}
\setlength{\tabcolsep}{4pt}
\begin{tabular}{l c c c c}
    \toprule
    \textbf{Method} & \textbf{Scene Size} & \textbf{LPIPS$\downarrow$} & \textbf{T-LPIPS$\downarrow$} & \textbf{DISTS$\downarrow$} \\
    \midrule
    Per-frame 3DGS & 3.20 GB & 0.243 & 0.315 & 0.176 \\
    w/o Compression & \cellcolor{tab_second}{767 MB} & \cellcolor{tab_first}{0.139} & \cellcolor{tab_first}{0.059} & \cellcolor{tab_first}{0.046} \\
    Ours-full & \cellcolor{tab_first}{152 MB} & \cellcolor{tab_second}{0.143} & \cellcolor{tab_second}{0.068} & \cellcolor{tab_second}{0.051} \\
    \bottomrule
\end{tabular}
\label{tab:compress_ablation}
\end{table}

\subsection{Quantitative Comparison}   
Quantitative results are presented in Tab.~\ref{tab:neural-3d_and_nvda-dyn_main_tab} and Tab.~\ref{tab:stereo_quantitative}. 
PSNR and SSIM are sensitive to subtle spatial misalignments and can produce inflated scores for over-smoothed outputs. This explains why Instant4D achieves strong PSNR and SSIM despite its heavily blurred textures. Perceptual metrics including LPIPS and DISTS tolerate minor geometric shifts and align better with human visual perception, as validated in Sharp~\cite{mescheder2026sharp}. When replacing the feedforward 3DGS backbone with InfiniSplat, we observe a slight degradation in quantitative metrics; we therefore adopt Sharp as the 3DGS backbone of Mono4D. 
We further compare the storage of reconstructed 4D scenes in Tab.~\ref{tab:storage_compare}. This evaluation is conducted on the Vista4D evaluation dataset~\cite{lin2026vista4d} with 30 sampled scenes; each video contains 49 frames at a resolution of $1280\times720$. Mono4D achieves favorable storage efficiency; its scene size is slightly larger than that of SplineGS, yet it outperforms the remaining methods.
Overall, our method outperforms baseline approaches on most evaluation metrics.

\begin{table}[t]
\centering
\small
\renewcommand{\arraystretch}{1}
\caption{Ablation study on Neural‑3D‑Video.}
\setlength{\tabcolsep}{5pt}
\begin{tabular}{l ccc}
\toprule
\textbf{Method} & \textbf{LPIPS$\downarrow$} & \textbf{T-LPIPS$\downarrow$} & \textbf{DISTS$\downarrow$} \\
\midrule
w/o temporal consolidation & 0.243 & 0.315 & 0.176 \\
w/o Gaussian assignment & \cellcolor{tab_second}{0.189} & \cellcolor{tab_second}{0.176} & \cellcolor{tab_second}{0.082} \\
w/o \makecell[l]{feature matching \\ and spatial fusion} & 0.205 & 0.178 & 0.134 \\
\midrule
Ours-full & \cellcolor{tab_first}{0.143} & \cellcolor{tab_first}{0.068} & \cellcolor{tab_first}{0.051} \\
\bottomrule
\end{tabular}
\label{tab:ablation}
\end{table}

\subsection{Ablation study}
We conduct quantitative ablation evaluations in Tab.~\ref{tab:ablation}, and further present qualitative ablation in Fig.~\ref{fig:ablation}.
Without our geometry-aligned temporal Gaussian consolidation scheme, independently running a feedforward 3DGS model frame by frame introduces noticeable inter-frame artifacts at static-dynamic boundaries. These temporal artifacts degrade perceptual metrics substantially relative to our full method, which preserves favorable inter-frame consistency.
When the boundary-aware Gaussian assignment module is removed, edges of moving objects such as hair strands are misassigned to the background. Without cross-frame feature matching and spatial fusion, blurry textures appear in background regions, while our full method can preserve consistent reconstruction of background textures.
We further conduct ablation studies for our motion-aware spatiotemporal Gaussian encoding in Tab.~\ref{tab:compress_ablation}. We select the first 50 frames of each scene from the Neural-3D-Video dataset. Per-frame 3DGS inference yields the worst perceptual metrics and consumes 3.20 GB of storage. The uncompressed baseline occupies 767 MB and achieves LPIPS of 0.139, T-LPIPS of 0.059, and DISTS of 0.046. In comparison, our full method reduces the storage to 152 MB at LPIPS 0.143, T-LPIPS 0.068, and DISTS 0.051. This demonstrates that our compression strategy drastically reduces scene storage with a modest perceptual-quality trade-off. Additional ablation studies are provided in the Appendix.

\begin{table}[h!]
\centering
\small
\caption{Storage comparison with existing methods.}
\renewcommand{\arraystretch}{1}
\addtolength{\tabcolsep}{-4pt}
\begin{tabular}{cccccc}
\toprule
\textbf{Method} & SplineGS & Lyra & Instant4D & MoVieS & Ours \\
\midrule
\textbf{Size of 4D Scene}
& \cellcolor{tab_first}{135 MB}
& 2.70 GB
& 174 MB
& 641 MB
& \cellcolor{tab_second}{152 MB} \\
\bottomrule
\end{tabular}
\label{tab:storage_compare}
\end{table}

%% file: sec/suppl.tex
\maketitlesupplementary

\section{Supplementary Video Demo}
Supplementary video demos are provided to visually present qualitative results and demonstrate the superior viewing experience. The demo input monocular videos are collected from NeoVerse~\cite{yang2026neoverse}, ReCamMaster~\cite{bai2025recammaster}, Vista4D evaluation dataset~\cite{lin2026vista4d}, 4DAnyone~\cite{jin20264danyone}, AIGC‑generated videos, and online‑sourced data. Our supplementary videos include qualitative comparisons against baseline approaches, as well as dynamic novel view rendering results of Mono4D under diverse in‑the‑wild monocular video inputs.
These videos demonstrate our superior temporal consistency and rendering quality compared to baseline approaches.

\section{Additional Baseline Details}
We also incorporate additional baselines across three categories for a comprehensive evaluation: Lyra represents feedforward 4D reconstruction, which distills implicit 3D knowledge from video diffusion into explicit 3D Gaussian representations and supports static and dynamic scene generation. ReCamMaster is a camera-controlled video generation model, which adopts a distinctive frame-dimension conditioning scheme to preserve cross-frame appearance and temporal-dynamic synchronization. SplineGS adopts per-scene 4DGS optimization, employing motion-adaptive splines to model continuous Gaussian motion trajectories for dynamic scenes.

\begin{table*}[t]
\centering
\small
\renewcommand{\arraystretch}{0.95}
\vspace{-0.4em}
\setlength{\tabcolsep}{1.2pt}
\caption{Quantitative comparison with different dynamic mask segmentation models.}
\vspace{-0.4em}
\begin{tabular}{lcccccc}
\toprule
\textbf{Method} & \textbf{PSNR$\uparrow$} & \textbf{SSIM$\uparrow$} & \textbf{LPIPS$\downarrow$} & \textbf{T-LPIPS$\downarrow$} & \textbf{DISTS$\downarrow$} & \textbf{Cost Time} \\
\midrule
GMOS & \textbf{21.30} & \textbf{0.719} & \textbf{0.143} & \textbf{0.068} & \textbf{0.051} & \textbf{70.8s} \\
GeoMotion & 18.16 & 0.554 & 0.371 & 0.154 & 0.187 & 245.4s \\
SegAnyMo & 19.32 & 0.645 & 0.254 & 0.096 & 0.083 & 462.5s \\
\bottomrule
\end{tabular}
\label{tab:compare_dyn_seg}
\end{table*}

\vspace{0.8em}

\begin{table*}[t]
\centering
\small
\renewcommand{\arraystretch}{0.95}
\vspace{-0.4em}
\setlength{\tabcolsep}{1.2pt}
\caption{Quantitative comparison with different mask matting models.}
\vspace{-0.4em}
\begin{tabular}{lcccccc}
\toprule
\textbf{Method} & \textbf{PSNR$\uparrow$} & \textbf{SSIM$\uparrow$} & \textbf{LPIPS$\downarrow$} & \textbf{T-LPIPS$\downarrow$} & \textbf{DISTS$\downarrow$} & \textbf{Cost Time} \\
\midrule
VideoMaMa & \textbf{21.30} & \textbf{0.719} & \textbf{0.143} & \textbf{0.068} & \textbf{0.051} & \textbf{133.4s} \\
SAM2Matting & 20.55 & 0.670 & 0.213 & 0.084 & 0.075 & 194.1s \\
MatAnyone & 19.87 & 0.649 & 0.257 & 0.114 & 0.093 & 121.4s \\
\bottomrule
\end{tabular}
\label{tab:compare_matting}
\end{table*}

\vspace{0.8em}

\begin{table*}[t]
\centering
\small
\renewcommand{\arraystretch}{0.95}
\vspace{-0.4em}
\setlength{\tabcolsep}{1.2pt}
\caption{Quantitative comparison with different camera pose estimation models.}
\vspace{-0.4em}
\begin{tabular}{lcccccc}
\toprule
\textbf{Method} & \textbf{PSNR$\uparrow$} & \textbf{SSIM$\uparrow$} & \textbf{LPIPS$\downarrow$} & \textbf{T-LPIPS$\downarrow$} & \textbf{DISTS$\downarrow$} & \textbf{Cost Time} \\
\midrule
VGGT-Omega & \textbf{21.30} & \textbf{0.719} & \textbf{0.143} & \textbf{0.068} & \textbf{0.051} & \textbf{23.1s} \\
DAV3 & 18.47 & 0.538 & 0.292 & 0.130 & 0.121 & 135.5s \\
Pi3 & 20.61 & 0.665 & 0.207 & 0.093 & 0.84 & 27.2s \\
\bottomrule
\end{tabular}
\label{tab:compare_cam_esti}
\end{table*}

\section{Additional Evaluation}
\begin{figure*}[t]
\centering
\includegraphics[width=\textwidth]{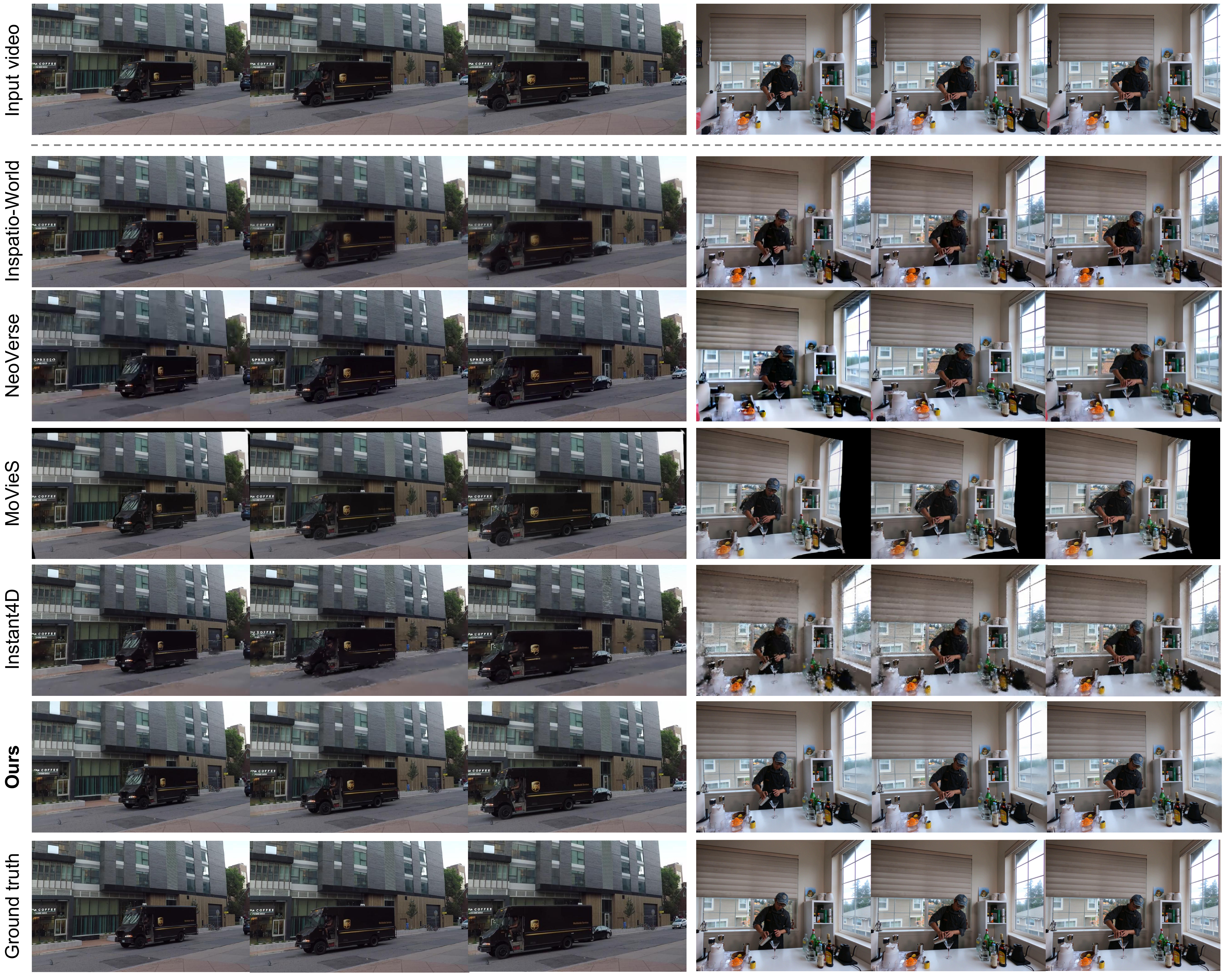}
\caption{Qualitative Comparison on Neural-3D-Video and NVIDIA-Dynamic-Scene datasets.}
\label{fig:neural3d_nvda_dyn_appendix}
\end{figure*}

\begin{figure*}[t]
\centering
\includegraphics[width=0.9\textwidth]{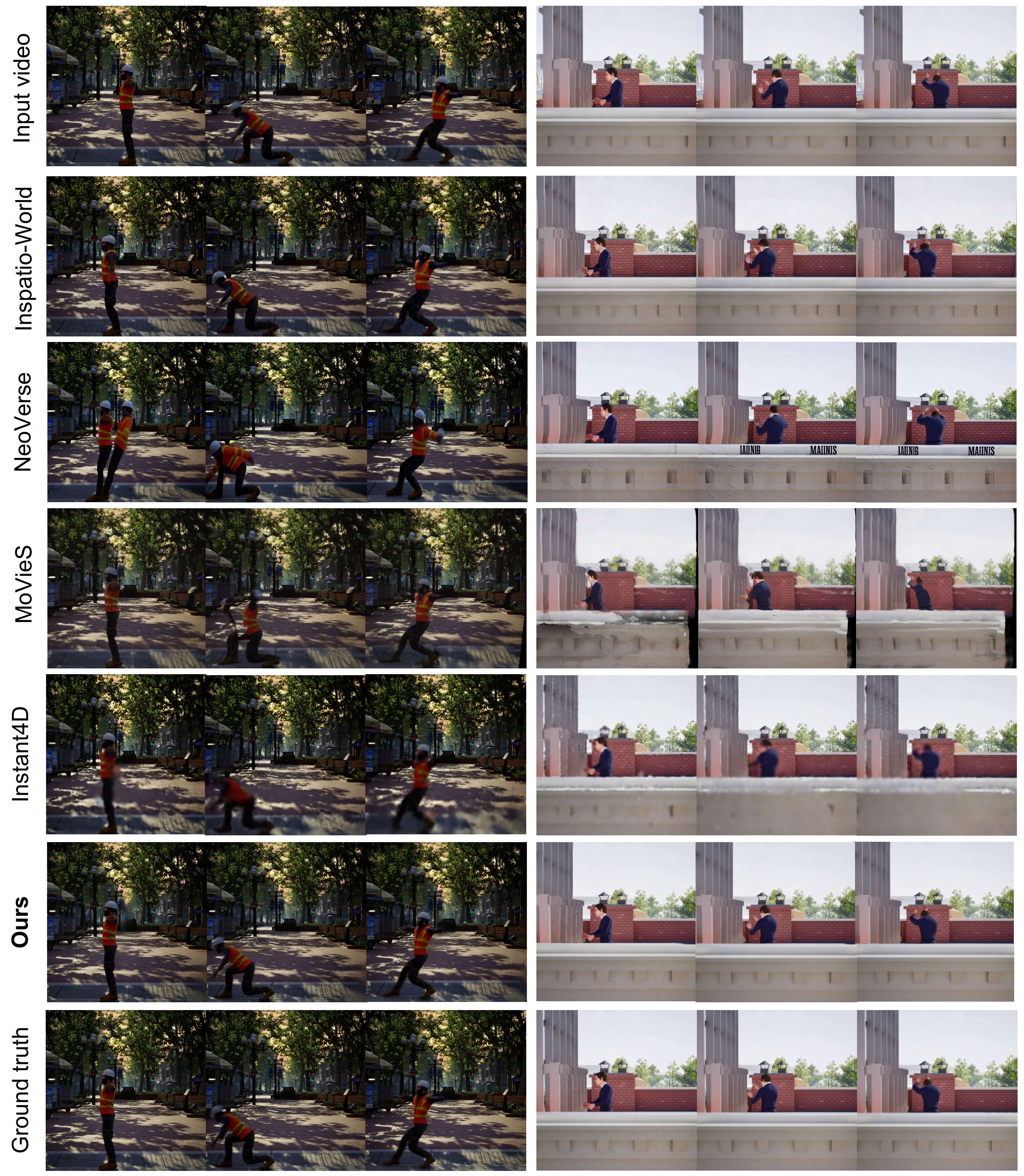}
\caption{Qualitative Comparison on StereoDataset.}
\label{fig:qualitative_stereo}
\end{figure*}

\paragraph{Qualitative comparison on the NVS benchmark.}
Additional qualitative results on Neural-3D-Video and NVIDIA-Dynamic-Scene are provided in Fig.~\ref{fig:neural3d_nvda_dyn_appendix}, while results on StereoDataset are shown in Fig.~\ref{fig:qualitative_stereo}. As shown in these figures, our approach consistently yields high-fidelity textures and temporally coherent novel-view renderings compared to baseline methods.

\begin{figure*}[t]
\centering
\includegraphics[width=\textwidth]{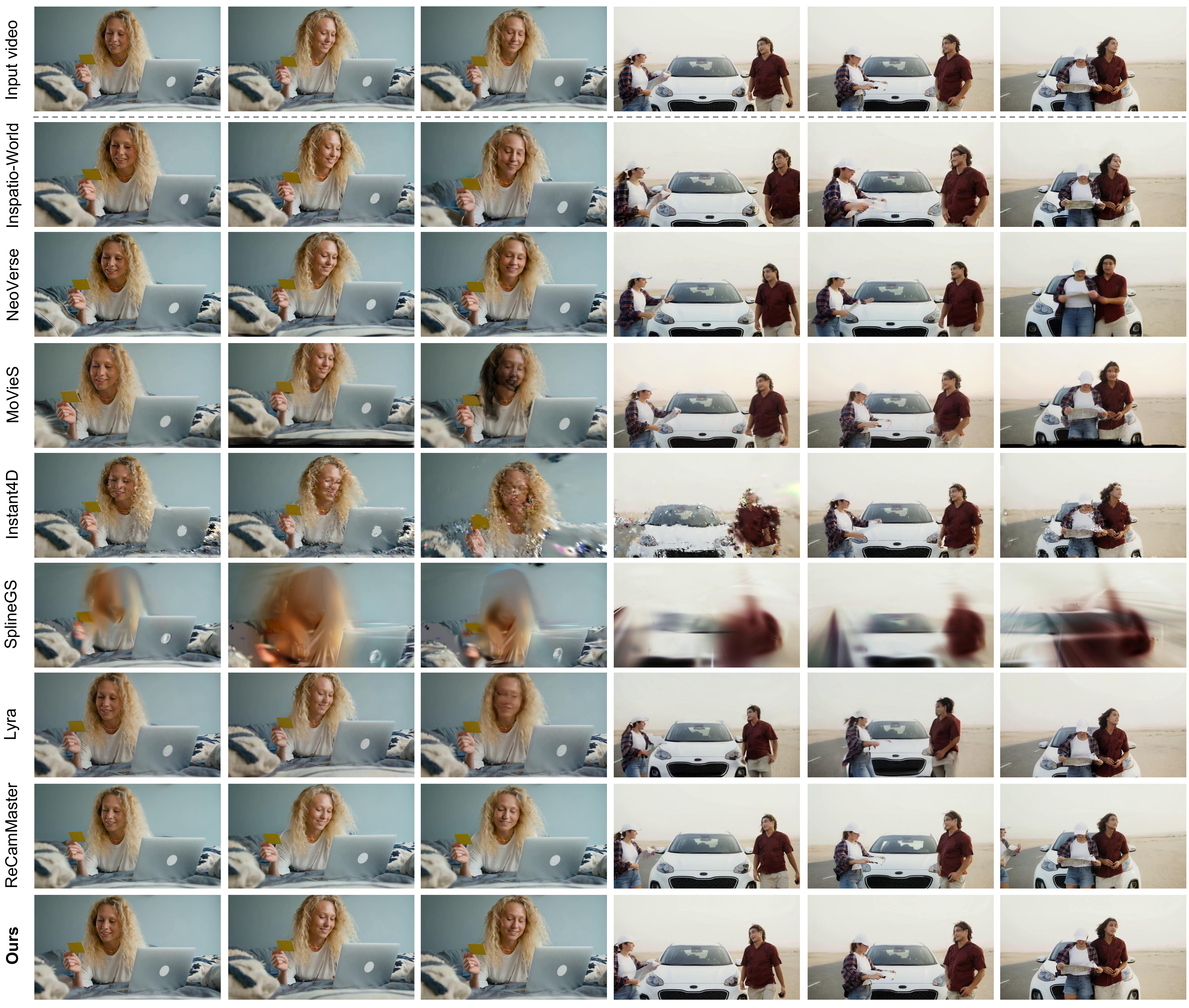}
\vspace{-1em}
\caption{Qualitative Comparison on Vista4D evaluation dataset.}
\label{fig:qualitative_vista4d}
\end{figure*}

\paragraph{Qualitative and quantitative comparisons on the Vista4D evaluation dataset.}
We also provide qualitative comparisons on the in-the-wild monocular Vista4D evaluation dataset, as shown in Fig.~\ref{fig:qualitative_vista4d}. This dataset contains 110 captured monocular videos without synchronized multi-view data, along with camera parameters and precomputed dynamic masks. All videos are at 1280×720 resolution, though we only utilize the RGB videos as input for evaluation. All samples in the Vista4D evaluation dataset are collected from the DAVIS challenge dataset~\cite{pont20172017} and the Pexels website. We incorporate additional baselines for this evaluation, and our approach still achieves substantially better visual quality than baseline methods. We further conduct inference speed comparisons on the Vista4D evaluation dataset in Tab.~\ref{tab:inference_time}, and compare rendering FPS in Tab.~\ref{tab:render_fps}, where each video consists of exactly 49 frames. Even with preprocessing for dynamic masks and camera parameters, our method completes inference in about 10 minutes, comparable to MoVieS.

\begin{table*}[t]
\centering
\small
\renewcommand{\arraystretch}{0.82}
\caption{Inference time comparison on Vista4D evaluation dataset.}
\vspace{-0.4em}
\setlength{\tabcolsep}{1.2pt}
\begin{tabular}{ccccccccc}
    \toprule
    \textbf{Method} & Inspatio-World & NeoVerse & Lyra & MoVieS & Instant4D & SplineGS & RecamMaster & Ours \\
    \midrule
    \textbf{Inference Time} & 572s & 1862s & 3.1h & \textbf{495s} & 3244s & 20.5h & 1340s & 603s \\
    \bottomrule
\end{tabular}
\label{tab:inference_time}
\end{table*}

\begin{table*}[t]
\centering
\small
\renewcommand{\arraystretch}{1}
\caption{Rendering FPS comparison on Vista4D evaluation dataset.}
\vspace{-0.4em}
\setlength{\tabcolsep}{5pt}
\begin{tabular}{cccccc}
    \toprule
    \textbf{Method} & Lyra & MoVieS & Instant4D & SplineGS & Ours \\
    \midrule
    \textbf{Rendering FPS} & 167 & 87 & 135 & 219 & 260 \\
    \bottomrule
\end{tabular}
\label{tab:render_fps}
\end{table*}

\paragraph{Qualitative ablation on different dynamic mask segmentation models.} 
In Table~\ref{tab:compare_dyn_seg}, we use GMOS~\cite{xie2026gmos}, GeoMotion~\cite{he2026geomotion} and SegAnyMo\cite{Huang_2025_CVPR} to estimate dynamic mask sequences from input videos, with experiments conducted on the Neural-3D-Video dataset. We select GMOS for its best overall performance across all metrics.

\paragraph{Qualitative ablation on different mask matting models.} 
In Table~\ref{tab:compare_matting}, we use VideoMaMa~\cite{lim2026videomama}, SAM2Matting~\cite{shen2026sam2matting} and MatAnyone~\cite{yang2025matanyone} to matting dynamic mask sequences, with experiments conducted on Neural-3D-Video dataset. We select VideoMaMa for its best overall performance across all metrics.

\paragraph{Qualitative ablation on different camera pose estimation models.} 
In Table~\ref{tab:compare_cam_esti}, we use VGGT-Omega~\cite{wang2026vggt}, Depth Anything 3~\cite{depthanything3} and Pi3~\cite{wang2026pi} to estimate camera parameters from input videos, with experiments conducted on Neural-3D-Video dataset. We select VGGT-Omega for its best overall performance across all metrics.

\begin{figure*}[t]
\centering
\includegraphics[width=0.55\textwidth]{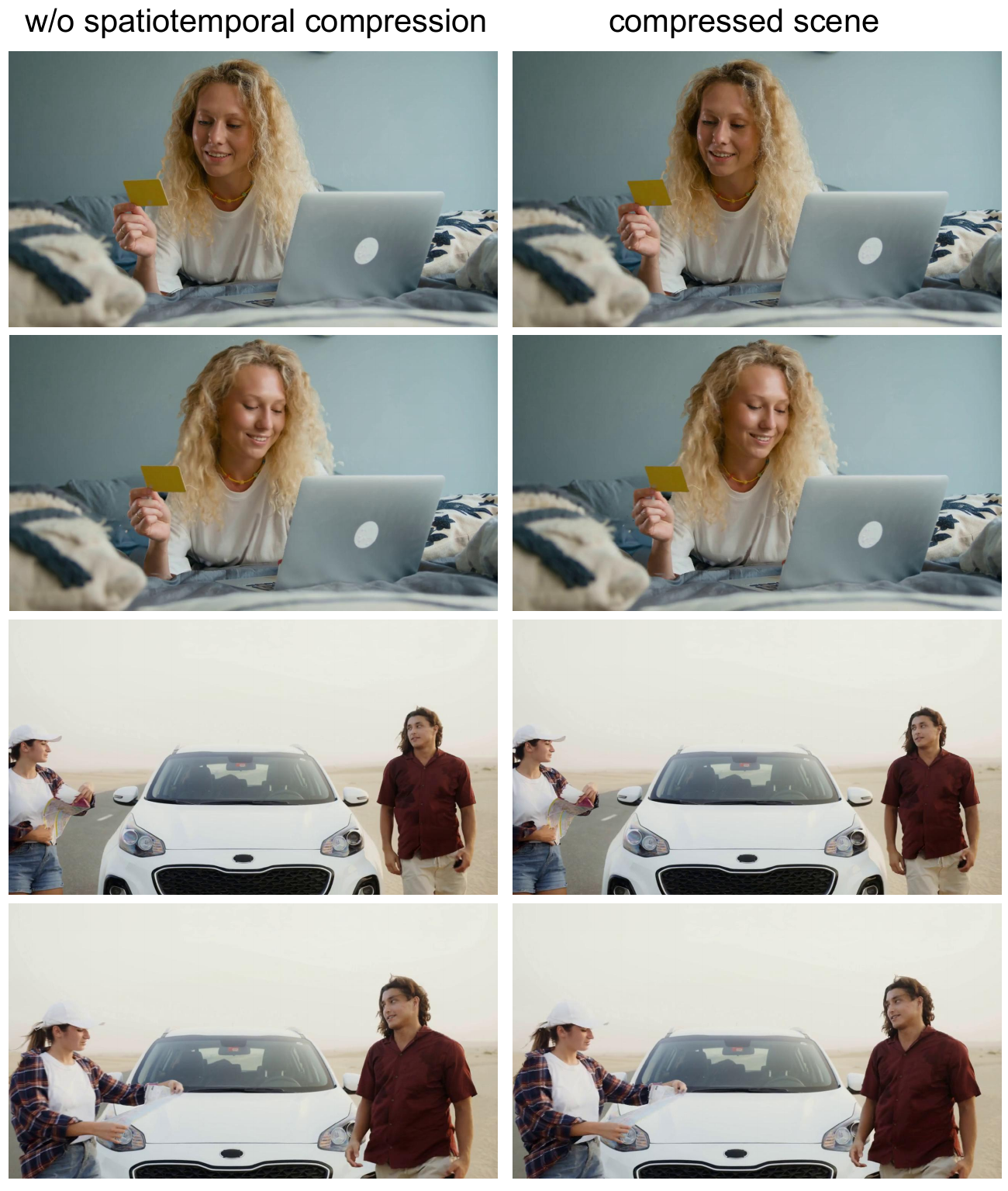}
\caption{Qualitative ablation of motion-aware spatiotemporal Gaussian encoding.}
\label{fig:ablation-compress}
\end{figure*}

\paragraph{Qualitative ablation on motion-aware spatiotemporal Gaussian encoding.} 
We present visual comparisons of spatiotemporal Gaussian compression (with and without it) on the Vista4D evaluation dataset, as shown in Fig.~\ref {fig:ablation-compress}. Our compression strategy introduces a modest perceptual quality trade-off in rendering, with quality differences barely perceptible to the human eye and only visible in fine structures such as hair strands, while reducing the storage footprint of the dynamic Gaussian sequence to roughly one-fifth of the original size.

\begin{figure*}[t]
\centering
\includegraphics[width=\textwidth]{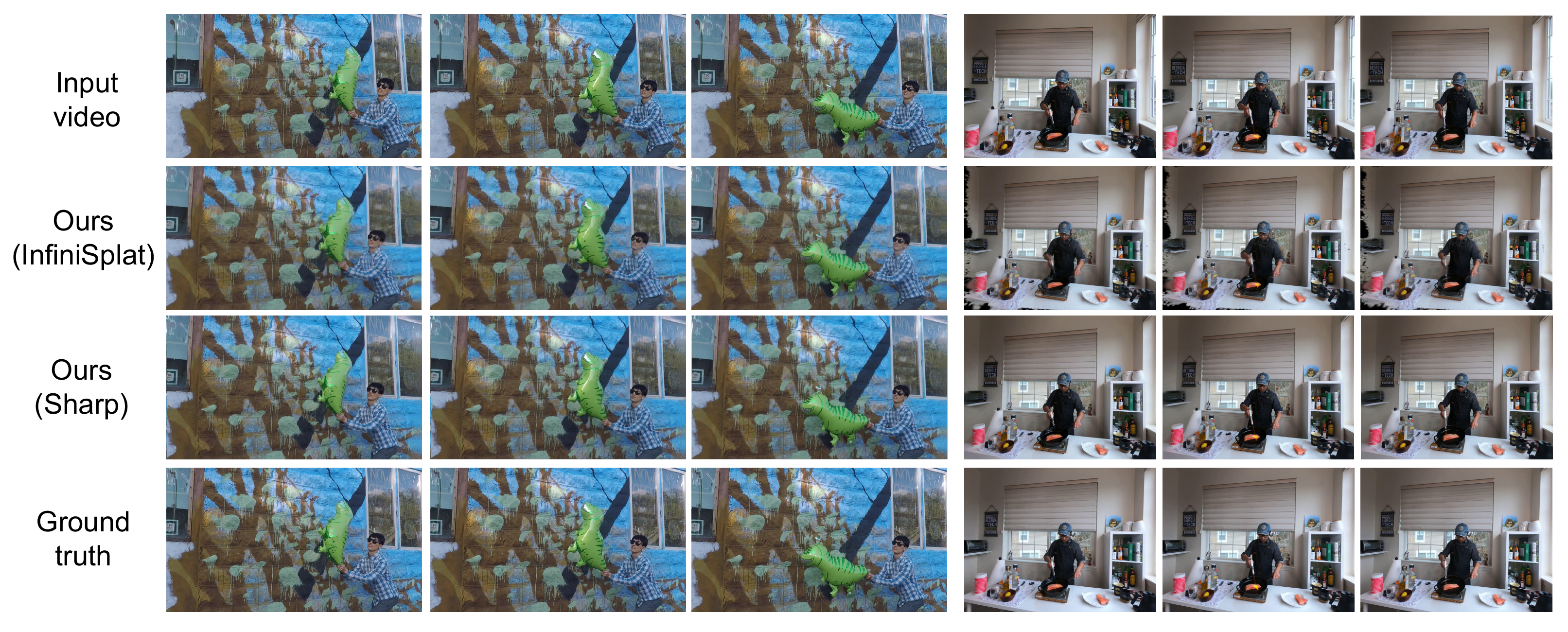}
\caption{Qualitative ablation of different feedforward 3DGS backbone on Neural-3D-Video and NVIDIA-Dynamic-Scene datasets.}
\label{fig:different_3dgs_backbone_N3DV_NvDyn}
\end{figure*}
\vspace{1em}

\begin{figure*}[t]
\centering
\includegraphics[width=\textwidth]{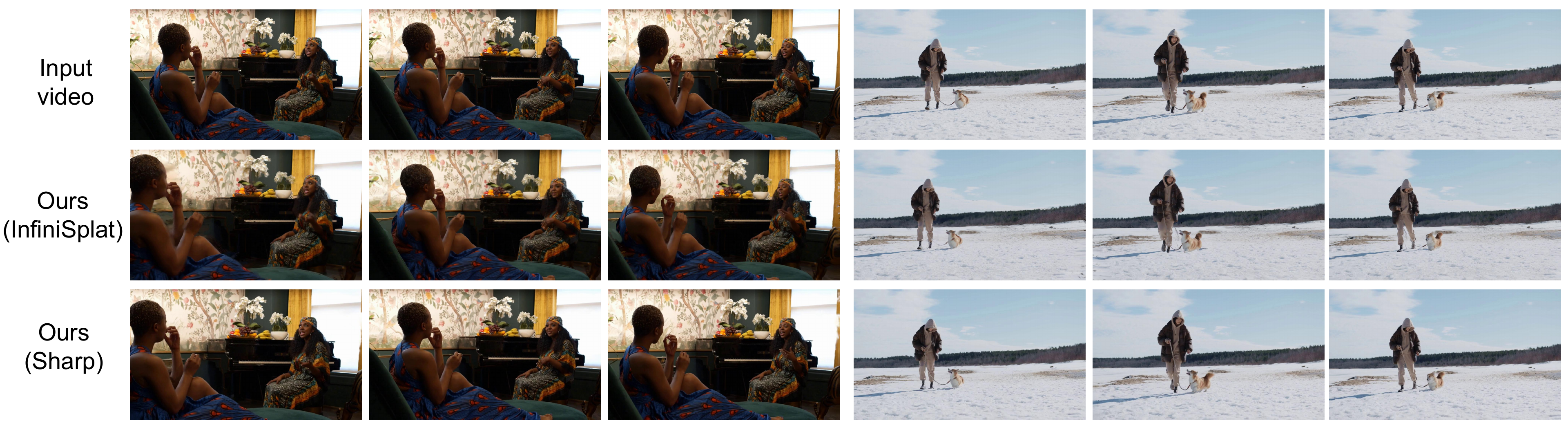}
\caption{Qualitative ablation of different feedforward 3DGS backbone on Vista4D evaluation dataset.}
\label{fig:different_3dgs_backbone_vista4d}
\end{figure*}
\vspace{1em}

\section{Generalization across Feedforward 3DGS Backbones}
We evaluate our framework on two diverse feedforward 3DGS backbones, Sharp~\cite{mescheder2026sharp} and InfiniSplat~\cite{wang2026infinisplat}, to validate Mono4D's generalization. Ablation experiments are conducted on the Neural-3D-Video, NVIDIA-Dynamic-Scene and Vista4D evaluation datasets in Fig~\ref{fig:different_3dgs_backbone_N3DV_NvDyn} and Fig~\ref{fig:different_3dgs_backbone_vista4d}. We observe that InfiniSplat sometimes yields artifacts on the moving foreground and its boundaries, and supports a slightly narrower novel-view rendering range compared with Sharp. For example, on the Neural-3D-Video dataset, InfiniSplat produces textureless black-hole artifacts at scene edges under the same novel look-at view setting. Therefore, we adopt Sharp as our feedforward 3DGS backbone. As the capabilities of 3D foundation models continue to grow, we believe our framework can efficiently transfer these advanced feedforward 3DGS models to the 4D reconstruction task, and the 4D reconstruction performance can be readily improved as the underlying feedforward 3DGS model advances.

\section{Evaluation Details}
In evaluations on the NVS benchmarks including Neural‑3D‑Video, NVIDIA‑Dynamic‑Scene, and StereoDataset, we use the synchronized multi‑view videos and camera parameters provided by each dataset. All evaluations are conducted on an NVIDIA H20 GPU. 
For each scene in our test datasets, we select one viewpoint as input and evaluate rendering quality on the four nearest neighboring viewpoints. For Neural-3D-Video, we evaluate on all 6 scenes, using the first 100 frames from each 300-frame video. We take cam07 among its 21 available views as the input view, and use cam05, cam06, cam08, and cam09 for evaluation. For NVIDIA-Dynamic-Scene, we use all 9 scenes and their full video frames. We select cam03 from its 12 views as the input, and evaluate on cam01, cam02, cam04, and cam05. For StereoDataset, which contains over 7000 scenes, we sample 30 scenes and use all 81 video frames for evaluation. We set cam02 as the input view out of its 6 views, with cam00, cam01, cam03, and cam04 serving as evaluation views.

Beyond conventional pixel-wise metrics such as PSNR and SSIM, which are sensitive to subtle spatial misalignments, we mainly adopt three perceptual metrics for quantitative evaluation: LPIPS~\cite{zhang2018unreasonable}, T-LPIPS~\cite{chu2020learning}, and DISTS~\cite{ding2020iqa}.

LPIPS measures the feature-space distance between the predicted image $\hat{I}$ and ground truth image $I$:
\begin{equation}
\text{LPIPS}(\hat{I},I)=\sum_{l}\frac{1}{H_lW_l}\sum_{h,w}\left|w_l\odot\left(\phi_l(\hat{I})_{h,w}-\phi_l(I)_{h,w}\right)\right|_2^2,
\end{equation}
where $\phi_l$ denotes the feature map extracted from the $l$-th layer of a pre-trained network, $w_l$ is the learned per-channel weight, and $H_l,W_l$ are the spatial dimensions of the feature map.

T‑LPIPS further extends LPIPS to quantify temporal consistency between adjacent frames, capturing inter‑frame temporal artifacts. Given consecutive predicted frames $\hat{I}_t,\hat{I}_{t+1}$ and corresponding ground truth frames $I_t, I_{t+1}$, it computes the distance between frame‑wise feature differences and averages over all adjacent frame pairs in a video:
\begin{equation}
\begin{aligned}
\text{T-LPIPS}= \sum_{l}\frac{1}{H_lW_l}\sum_{h,w} \bigg| w_l \odot \Big[
&\big(\phi_l(\hat{I}_{t+1})-\phi_l(\hat{I}_{t})\big) \\
-& \big(\phi_l(I_{t+1})-\phi_l(I_t)\big)
\Big] \bigg|_2^2.
\end{aligned}
\end{equation}

DISTS jointly evaluates structural and textural similarity by combining Pearson correlations between local mean and standard deviation maps of deep features extracted within spatial sliding windows:
\begin{equation}
\begin{aligned}
\text{DISTS}(\hat{I},I)= \sum_{l} \Big(
&\alpha_l\cdot\big(1-\text{corr}(\mu_{\phi_l(\hat{I})},\mu_{\phi_l(I)})\big) \\
+ &\beta_l\cdot\big(1-\text{corr}(\sigma_{\phi_l(\hat{I})},\sigma_{\phi_l(I)})\big)
\Big),
\end{aligned}
\end{equation}
where $\mu_{\phi_l},\sigma_{\phi_l}$ denote the local mean and standard deviation maps of layer-$l$ deep features, $\text{corr}(\cdot,\cdot)$ denotes Pearson correlation, and $\alpha_l,\beta_l$ are learned weights.

\section{Voxel-Based Background Fusion}
Our background completion pipeline employs a voxel-grid-based fusion strategy to aggregate multi-frame Gaussians into a unified background representation while eliminating spatial redundancy and temporal
inconsistencies.

\noindent\textbf{Spatial discretization.} We partition the 3D space into uniform voxel grids with edge length $\delta_v
= 0.05$ meters (5 cm). Each background Gaussian $\mathbf{g}_t^{(i)}$ from frame $t$ is assigned to voxel bin
$\mathbf{v}_{xyz} = \lfloor \mathbf{p}_t^{(i)} / \delta_v \rfloor$, where $\mathbf{p}_t^{(i)} \in \mathbb{R}^3$
denotes the 3D position of the Gaussian center.

\noindent\textbf{Multi-view aggregation.} For each non-empty voxel $\mathbf{v}_{xyz}$, we collect all assigned Gaussians
$\{\mathbf{g}_t^{(i)} \mid \mathbf{v}_{xyz} = \lfloor \mathbf{p}_t^{(i)} / \delta_v \rfloor\}$ and aggregate
their attributes as follows:
\begin{equation}
\bar{\mathbf{c}} = \frac{\sum_{i \in \mathcal{I}_v} \alpha_i \mathbf{c}_t^{(i)}}{\sum_{i \in \mathcal{I}_v} \alpha_i}, \quad
\bar{\mathbf{o}} = \frac{\sum_{i \in \mathcal{I}_v} \alpha_i \mathbf{o}_t^{(i)}}{\sum_{i \in \mathcal{I}_v} \alpha_i}, \quad
\bar{\mathbf{s}} = \max_{i \in \mathcal{I}_v} \mathbf{s}_t^{(i)}
\end{equation}
where $\mathcal{I}_v$ denotes the index set of Gaussians within voxel $\mathbf{v}_{xyz}$ and $\alpha_i$ is the
opacity of Gaussian $i$, so color and opacity are opacity-weighted (this is the confidence weighting
referred to in Sec.~\ref{dyn_recon}) while scale $\bar{\mathbf{s}}$ takes the maximum value to preserve
fine-grained geometric details. The centroid position is computed as the opacity-weighted mean:
\begin{equation}
\bar{\mathbf{p}} = \frac{\sum_{i \in \mathcal{I}_v} \alpha_i \mathbf{p}_t^{(i)}}{\sum_{i \in \mathcal{I}_v} \alpha_i}
\end{equation}

\noindent\textbf{Outlier filtering.} We apply three criteria to filter unreliable voxels:
\begin{enumerate}
  \item \textbf{Minimum view count}: Retain only voxels observed in at least $n_{\text{min}} = 2$ frames to
ensure multi-view consistency.
  \item \textbf{Opacity threshold}: Discard voxels with average opacity $\bar{\mathbf{o}} <
\tau_{\text{opacity}} = 0.1$, as low-opacity voxels typically correspond to noise or transient artifacts.
  \item \textbf{Scale bound}: Exclude voxels with maximum scale $\bar{\mathbf{s}} > \tau_{\text{scale}} =
1.0$ meters to suppress overly large splats, which cause rendering artifacts that may result from depth estimation errors or foreground contamination.
\end{enumerate}

The final fused background $\mathcal{G}_s$ consists of one representative Gaussian per valid
voxel, with aggregated attributes $\{\bar{\mathbf{p}}, \bar{\mathbf{c}}, \bar{\mathbf{o}}, \bar{\mathbf{s}},
\bar{\mathbf{r}}\}$, where rotation $\bar{\mathbf{r}}$ is inherited from the Gaussian with maximum opacity
within the voxel.

\section{Motion-Aware Spatiotemporal Gaussian Encoding}
\textbf{Intra-frame Importance-Aware Gaussian Pruning.} 
We compute the Gaussian opacity‑weighted scale importance score as $\eta_i = \alpha_i \cdot \frac{1}{3}\sum_{j=1}^{3} e^{s_{i,j}}$, and we retain the top-$r$ fraction by computing the $(1-r)$-th quantile threshold $\tau_r$ among all foreground Gaussians in frame $t$. A compression-ratio ablation on the Neural-3D-Video dataset is shown in Tab.~\ref{tab:ablation_compress_ratio}. We select $r=0.6$ since the visual quality barely degrades while the storage size is considerably reduced.

\begin{table*}[t]
\centering
\small
\renewcommand{\arraystretch}{1}
\caption{Ablation study of Gaussian retention-ratio $r$ on the Neural-3D-Video dataset.}
\vspace{-0.4em}
\setlength{\tabcolsep}{5pt}
\begin{tabular}{ccccc}
\toprule
\textbf{Retention ratio $r$} & \textbf{LPIPS$\downarrow$} & \textbf{T-LPIPS$\downarrow$} & \textbf{DISTS$\downarrow$} & \textbf{Storage} \\
\midrule
$r=1.0$ & 0.139 & 0.054 & 0.046 & 100\% \\
$r=0.6$ & 0.143 & 0.068 & 0.051 & 60\% \\
$r=0.4$ & 0.172 & 0.085 & 0.096 & 40\% \\
$r=0.2$ & 0.248 & 0.162 & 0.173 & 20\% \\
\bottomrule
\end{tabular}
\label{tab:ablation_compress_ratio}
\end{table*}

\noindent\textbf{Canonical Gaussian Motion Encoding.} Frame 0 uses K-means clustering to establish $K=64$ canonical clusters $\{C_k\}$ with centers $\{\boldsymbol{\mu}_k\}$, cluster index $k(i)$ denotes the precomputed cluster membership of canonical Gaussian $\mathbf{g}_i^0$ from frame‑0 K‑means clustering.
We define the temporal association set $\mathcal{A}_t = \{(i, j) \mid \mathbf{g}_i^0 \leftrightarrow \mathbf{g}_j^t\}$ and intra-cluster matched pairs $k$ as $\mathcal{A}_{t,k} = \{(i, j) \in \mathcal{A}_t \mid k(i) = k\}$, where $w_{ij}$ is the correspondence confidence weight. For each cluster $k$, we estimate the rigid transformation $(\mathbf{R}_k^t, \mathbf{t}_k^t)$ by solving the weighted orthogonal Procrustes problem over matched pairs:
\begin{equation}
(\mathbf{R}_k^t, \mathbf{t}_k^t) = \arg\min_{\mathbf{R}, \mathbf{t}} \sum_{(i,j) \in \mathcal{A}_{t,k}} w_{ij}\, \|\mathbf{p}_j^t - \mathbf{R}\,\mathbf{p}_i^0 - \mathbf{t}\|_2^2,
\end{equation}
which we solve in closed form via the Kabsch algorithm: (1) center the two matched point subsets of cluster $k$ by subtracting their cluster‑wise means $\bar{\mathbf{p}}_k^t$ and $\bar{\mathbf{p}}^{0,k}$, (2) compute the cross-covariance matrix $\mathbf{H} = \mathbf{P}_t \mathbf{P}_0^T$ where $\mathbf{P}_t, \mathbf{P}_0$ are the $3{\times}N_k$ centered coordinate matrices, (3) apply SVD to obtain $\mathbf{H} = \mathbf{U}\boldsymbol{\Sigma}\mathbf{V}^T$, (4) compute rotation as $\mathbf{R}_k^t = \mathbf{V}\mathbf{U}^T$ with reflection correction, and (5) compute translation as $\mathbf{t}_k^t = \bar{\mathbf{p}}_k^t - \mathbf{R}_k^t \bar{\mathbf{p}}^{0,k}$. This point-wise correspondence ensures a well-conditioned rigid alignment that respects the canonical cluster structure.

\noindent\textbf{Cluster activation.} Not all canonical clusters are active in every frame. We define $a_t^k \in \{0, 1\}$ as the activation indicator for canonical cluster $k$ in frame $t$, where $a_t^k = 1$ if at least one matched Gaussian pair exists in $\mathcal{A}_{t,k}$, and $a_t^k = 0$ otherwise. During decompression, only active clusters ($a_t^k = 1$) contribute Gaussians. New Gaussians that appear in frame $t$ without a canonical counterpart in frame 0 are assigned to their nearest canonical cluster $k' = \argmin_{k} \|\mathbf{p}_j^t - \boldsymbol{\mu}_k\|_2$ and treated as additional residuals. The set of canonical clusters $\mathcal{C}$ remains fixed starting from frame $0$ and is never augmented with newly‑appearing Gaussians. Conversely, canonical Gaussians that become occluded or leave the scene in frame $t$ have no valid temporal matches and are omitted during decompression.

\noindent\textbf{K-sensitivity.} We report the effect of the number of canonical clusters $K$ on scene size, LPIPS, T-LPIPS, and DISTS on the Neural-3D-Video dataset in Tab.~\ref{tab:k_sensitivity}. We select \(K=64\) as it achieves a good trade-off between reconstruction quality and storage overhead.

\begin{table*}[t]
\centering
\small
\renewcommand{\arraystretch}{1}
\caption{Ablation study of canonical cluster number $K$ on reconstruction quality and storage.}
\setlength{\tabcolsep}{5pt}
\begin{tabular}{cccccc}
\toprule
\textbf{Canonical clusters} & \textbf{Size of 4D Scene} & \textbf{LPIPS$\downarrow$} & \textbf{T-LPIPS$\downarrow$} & \textbf{DISTS$\downarrow$} \\
\midrule
$K=16$  & 134 MB & 0.155 & 0.072 & 0.054 \\
$K=32$  & 128 MB & 0.150 & 0.068 & 0.050 \\
$K=64$  & 152 MB & 0.143 & 0.068 & 0.051 \\
$K=128$ & 176 MB & 0.146 & 0.065 & 0.049 \\
$K=256$ & 230 MB & 0.141 & 0.062 & 0.045 \\
\bottomrule
\end{tabular}
\label{tab:k_sensitivity}
\end{table*}

\noindent\textbf{Mixed-precision Attribute Quantization.}
We adopt mixed-precision quantization for compact Gaussian attribute storage. Specifically, temporal position residuals $\boldsymbol{\delta}_i^t$ are quantized with 10-bit precision to preserve subtle geometric motion details, while appearance attributes including color, scale and opacity employ 8-bit quantization. Since cluster-level rigid transformations only model geometric motion, they cannot capture appearance variations across frames, making direct per-frame quantization feasible for these visual properties. During reconstruction, cluster-level rotation updates Gaussian orientations, whereas scale, color and opacity are quantized frame-by-frame without canonical Gaussian prediction or residual compensation.

\section{Limitation}
\begin{figure*}[b]
\centering
\includegraphics[width=0.6\textwidth]{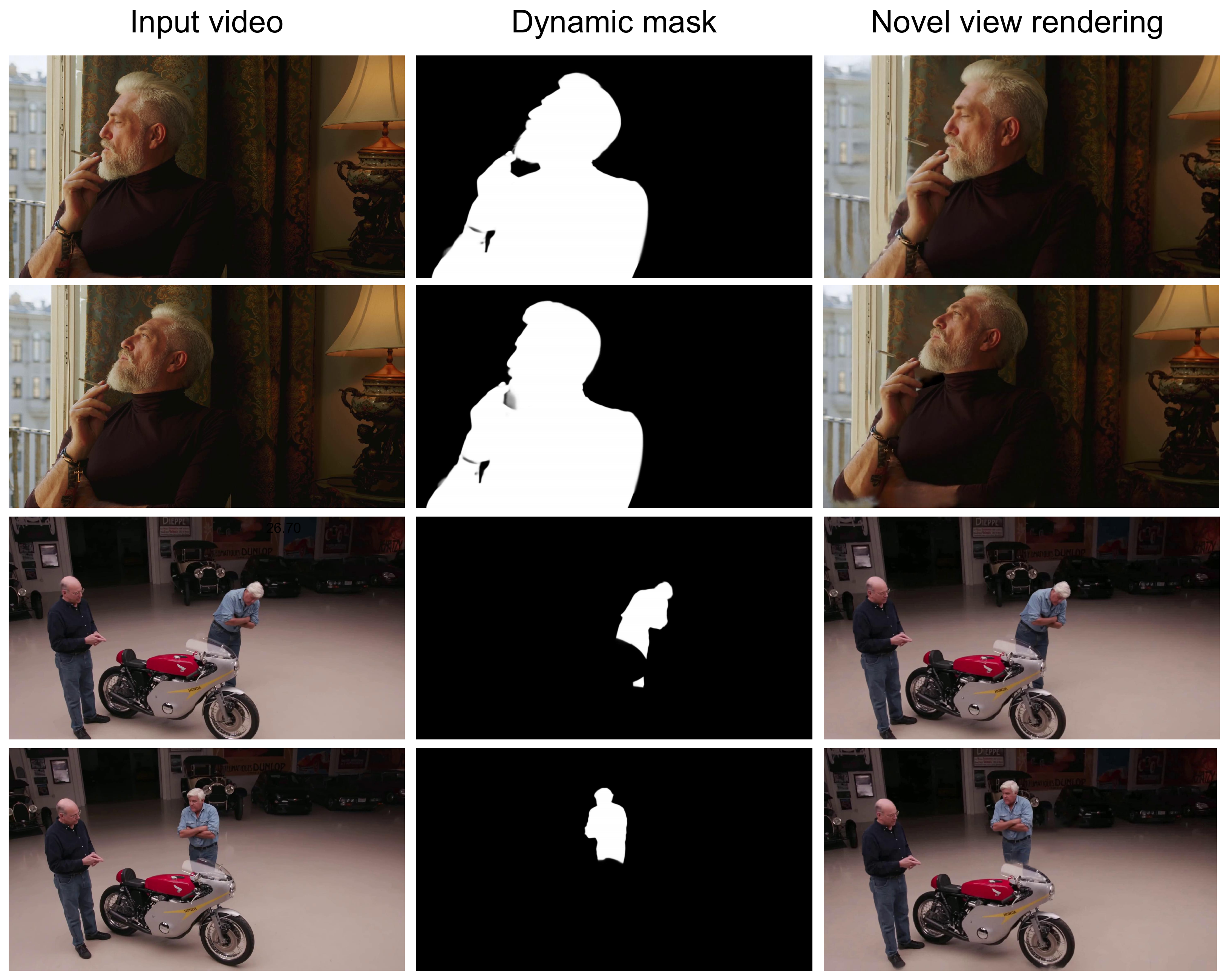}
\caption{Failure cases. Reconstruction artifacts arise from imperfect dynamic mask segmentation and inaccurate depth prediction in challenging regions.}
\label{fig:failure_cases}
\end{figure*}

Our method is constrained by the performance of the adopted dynamic mask segmentation model~\cite{xie2026gmos}. As shown in Fig.~\ref{fig:failure_cases}, if this model fails to fully detect and segment all moving subjects in the video, it will incorrectly model undetected dynamic objects as static‑background regions in the reconstructed 4D scene. For instance, the cigarette held by the man in the first case and the man at the bottom left corner in the second case are not recognized as dynamic objects. Our method is also limited by the capability of the underlying 3D reconstruction model~\cite{mescheder2026sharp}, which suffers from long-tail depth prediction challenges. In the second case, inaccurate depth estimation for the motorcycle windshield leads to failed reconstruction of the legs of the man in the blue shirt. Furthermore, for long video sequences spanning hundreds of frames, the reconstructed 4D scene still occupies considerable storage space even with our spatiotemporal Gaussian compression scheme, which motivates the further development of more efficient compression algorithms tailored for Gaussian sequences.

\vspace{1em}

